%% file: main.tex
\documentclass[10pt,twocolumn,letterpaper]{article}

\PassOptionsToPackage{table}{xcolor}

\usepackage[pagenumbers]{cvpr}

\input{preamble}
\definecolor{cvprblue}{rgb}{0.21,0.49,0.74}
\usepackage[pagebackref,breaklinks,colorlinks,allcolors=cvprblue]{hyperref}

\def\confName{CVPR}
\def\confYear{2027}

\usepackage{booktabs}
\usepackage{multirow}
\usepackage{tabularx}
\usepackage{siunitx}
\usepackage{pifont}
\usepackage{dsfont}
\usepackage{etoc}
\InputIfFileExists{local-cache.tex}{}{}
\usepackage{tikz}
\usetikzlibrary{arrows.meta,decorations.pathreplacing,shapes.geometric}
\usepackage{pgfplots}
\pgfplotsset{compat=1.18}
\input{figures/palette}
\input{figures/plot_style}

\definecolor{blue-violet}{rgb}{0.54, 0.17, 0.89}
\definecolor{nicegreen}{RGB}{102, 204, 102}
\definecolor{niceorange}{RGB}{255,140,0}
\definecolor{niceyellow}{RGB}{255,215,0}
\definecolor{good}{RGB}{220,240,220}
\definecolor{warn}{RGB}{255,245,210}
\definecolor{bad}{RGB}{255,225,200}
\definecolor{darkpink}{rgb}{0.86, 0.19, 0.48}
\definecolor{darkforest}{RGB}{0, 80, 30}

\def\ours{\texttt{MCL-VLA}}

\title{MCL-VLA: Multiple Choice Driving with Vision-Language-Action Models}

\author{
   Amaia Cardiel\textsuperscript{1,2} \quad
   Monika Wysocza\'{n}ska\textsuperscript{2} \quad
   Sara Meziane\textsuperscript{3} \quad
   Ellington Kirby\textsuperscript{2} \\
   \'{E}loi Zablocki\textsuperscript{2} \quad
   Elias Ramzi\textsuperscript{2} \quad
   Eric Gaussier\textsuperscript{1}
   \vspace{0.3cm} \\
   \textsuperscript{1}APTIKAL, LIG, Universit\'{e} Grenoble Alpes \quad
   \textsuperscript{2}Valeo.ai \quad
   \textsuperscript{3}Sorbonne Universit\'{e} \\
   {\tt\small \{firstname.lastname\}@valeo.com}
}
\begin{document}
\etocdepthtag.toc{main}
\twocolumn[{\renewcommand\twocolumn[1][]{#1}\maketitle\input{figures/teaser_timeline}}]
\input{sec/0_abstract}
\input{sec/1_intro}
\input{sec/2_related_works}
\input{sec/3_method}

\input{sec/4_experiments}

\input{sec/5_conclusion}

\section*{Acknowledgements}
\label{sec:acknowledgements}
This work was granted access to the HPC resources of IDRIS under the allocations AD011014446R3, A0201017542 and A0201016203 made by GENCI. The work was also supported by the European Union’s Horizon Europe research and innovation programme under grant agreement number 101214398 (ELLIOT).

{
    \small
    \bibliographystyle{ieeenat_fullname}
    \bibliography{main}
}
\input{sec/X_suppl}

\end{document}

%% file: figures/palette.tex
\definecolor{hypFast}{HTML}{0B6E99}
\definecolor{hypMed}{HTML}{EDAE49}
\definecolor{hypSlow}{HTML}{D1495B}
\colorlet{hypMedText}{hypMed!72!black}
\definecolor{palInk}{HTML}{263544}
\definecolor{palSlate}{HTML}{6E7F8D}
\definecolor{palFlame}{HTML}{E8713C}
\definecolor{palFlameCore}{HTML}{F7C65E}

%% file: figures/plot_style.tex
\pgfplotsset{
  paper axis/.style={
    scale only axis,
    axis lines=left, axis line style={-, palSlate!70, line width=0.4pt},
    tick align=outside, major tick length=2pt, tick style={palSlate!70, line width=0.4pt},
    tick label style={font=\scriptsize, text=palSlate},
    scaled ticks=false,
    label style={font=\scriptsize, text=palInk},
    xlabel style={yshift=3pt},
    ylabel style={yshift=-3pt},
    title style={font=\scriptsize, text=palInk, align=center, yshift=-4pt},
    grid=major, grid style={palSlate!15, line width=0.3pt},
    axis on top=false,
    every axis plot/.append style={line join=round, line cap=round},
  },
  hyp fast/.style={color=hypFast},
  hyp med/.style={color=hypMed},
  hyp slow/.style={color=hypSlow},
}

%% file: figures/teaser_timeline.tex
\begingroup
\def\tlDir{figures/teaser_timeline}
\def\tlShiftF{-0.2}\def\tlShiftM{0.6}%
\def\tlFrames{1/1/open road, 2/2.5/works ahead, 3/4/left lane busy, 4/8/going around, 5/14.75/road clear}
\DeclareRobustCommand\tlGlyphExec{\tikz[baseline=-0.6ex]{\draw[palInk, line width=1.1pt, line cap=round] (0,0) -- (0.32,0); \fill[white] (0.32,0) circle (2.1pt); \fill[palInk] (0.32,0) circle (1.5pt);}}%
\DeclareRobustCommand\tlGlyphOther{\tikz[baseline=-0.6ex]{\begin{scope}[opacity=0.6]\draw[palInk, line width=0.45pt, line cap=round] (0,0) -- (0.32,0); \fill[palInk] (0.32,0) circle (1.1pt);\end{scope}}}%
\begin{center}
\captionsetup{type=figure}%
\input{figures/timeline}
\caption{\textbf{Explicit driving hypotheses along a closed-loop drive.} Top: frames of a Bench2Drive route with
  road works blocking the lane, and the three hypotheses (alternative trajectories) of \ours{} over the next \SI{2.5}{\second}: the executed one
  solid with a thick path (\tlGlyphExec), the other two translucent with a thin path (\tlGlyphOther). Bottom: at every step, the probability, predicted by the scorer of \ours{}, that each hypothesis is the best one,
  as stacked bands that sum to one; the executed hypothesis is the most probable one. Without supervision on their behavior, the hypotheses specialize by speed (fast,
  medium and slow). The scorer executes the fast hypothesis on the open road, the slow one behind the
  works while the left lane is busy, the medium one to go around them, and the fast one again once the road is
  clear.}
\label{fig:teaser}
\end{center}
\endgroup

%% file: figures/timeline.tex
\begingroup
\def\tlW{17.40}\def\tlG{0.80}\def\tlGap{0.20}
\pgfmathsetmacro\tlFW{(\tlW-\tlG-4*\tlGap)/5}\pgfmathsetmacro\tlFH{\tlFW*9/16}
\def\tlFY{2.86}
\def\tlPXa{\tlG}\def\tlPXb{\tlW}
\def\tlPYa{0.62}\def\tlPYb{2.02}
\pgfmathsetmacro\tlPW{\tlPXb-\tlPXa}\pgfmathsetmacro\tlPH{\tlPYb-\tlPYa}
\def\tlSYa{0.40}\def\tlSYb{0.53}
\colorlet{tlHyp0}{hypFast}\colorlet{tlHyp1}{hypMed}\colorlet{tlHyp2}{hypSlow}
\colorlet{tlTxt0}{hypFast}\colorlet{tlTxt1}{hypMedText}\colorlet{tlTxt2}{hypSlow}
\def\tlName#1{\ifcase#1 fast\or medium\or slow\fi}
\pgfplotstableread[col sep=comma]{\tlDir/scores.csv}\tlTable
\pgfplotstablegetrowsof{\tlTable}\pgfmathtruncatemacro\tlLast{\pgfplotsretval-1}
\pgfplotstablegetelem{0}{t}\of\tlTable\edef\tlTmin{\pgfplotsretval}
\pgfplotstablegetelem{1}{t}\of\tlTable\edef\tlTone{\pgfplotsretval}
\pgfplotstablegetelem{\tlLast}{t}\of\tlTable\edef\tlTmax{\pgfplotsretval}
\pgfmathsetmacro\tlDt{\tlTone-\tlTmin}
\def\tlX#1#2{\pgfmathsetmacro#1{\tlPXa+((#2)-\tlTmin)/(\tlTmax-\tlTmin)*\tlPW}}
\def\tlRow#1{%
  \pgfplotstablegetelem{#1}{fast}\of\tlTable\edef\tlF{\pgfplotsretval}%
  \pgfplotstablegetelem{#1}{medium}\of\tlTable\edef\tlM{\pgfplotsretval}%
  \pgfplotstablegetelem{#1}{slow}\of\tlTable\edef\tlS{\pgfplotsretval}%
  \pgfmathtruncatemacro\tlK{(\tlF>=\tlM && \tlF>=\tlS) ? 0 : ((\tlM>=\tlS) ? 1 : 2)}}
\xdef\tlSegs{}\xdef\tlSegK{-1}\xdef\tlSegA{\tlTmin}\xdef\tlPrevT{\tlTmin}
\xdef\tlMaxF{-1}\xdef\tlMaxM{-1}\xdef\tlMaxS{-1}
\xdef\tlRunZ{-1/0/0}\xdef\tlRunI{-1/0/0}\xdef\tlRunII{-1/0/0}%
\def\tlRunName#1{\ifcase#1 tlRunZ\or tlRunI\or tlRunII\fi}
\def\tlRunParse#1/#2/#3\relax{\def\tlRunL{#1}\def\tlRunA{#2}\def\tlRunB{#3}}
\def\tlCloseSeg#1#2#3{%
  \edef\tlRunOld{\csname\tlRunName{#3}\endcsname}\expandafter\tlRunParse\tlRunOld\relax
  \pgfmathtruncatemacro\tlLonger{((#2)-(#1))>\tlRunL}%
  \ifnum\tlLonger=1 \pgfmathsetmacro\tlRunNew{(#2)-(#1)}%
    \expandafter\xdef\csname\tlRunName{#3}\endcsname{\tlRunNew/#1/#2}\fi}
\foreach \tlr in {0,...,\tlLast}{%
  \pgfplotstablegetelem{\tlr}{t}\of\tlTable\edef\tlT{\pgfplotsretval}%
  \tlRow{\tlr}%
  \ifnum\tlSegK<0 \xdef\tlSegK{\tlK}\fi
  \ifnum\tlK=\tlSegK\relax\else
    \pgfmathsetmacro\tlB{(\tlPrevT+\tlT)/2}%
    \tlCloseSeg{\tlSegA}{\tlB}{\tlSegK}%
    \xdef\tlSegs{\tlSegs\tlSegA/\tlB/\tlSegK,}\xdef\tlSegA{\tlB}\xdef\tlSegK{\tlK}%
  \fi
  \xdef\tlPrevT{\tlT}%
  \pgfmathtruncatemacro\tlIn{(\tlT>=\tlTmin+0.06*(\tlTmax-\tlTmin)) && (\tlT<=\tlTmax-0.06*(\tlTmax-\tlTmin))}%
  \ifnum\tlIn=0 \def\tlF{-2}\def\tlM{-2}\def\tlS{-2}\fi%
  \pgfmathtruncatemacro\tlNew{\tlF>\tlMaxF}\ifnum\tlNew=1
    \pgfmathsetmacro\tlc{\tlS+\tlM+\tlF/2}\xdef\tlMaxF{\tlF}\xdef\tlLabFT{\tlT}\xdef\tlLabFY{\tlc}\fi
  \pgfmathtruncatemacro\tlNew{\tlM>\tlMaxM}\ifnum\tlNew=1
    \pgfmathsetmacro\tlc{\tlS+\tlM/2}\xdef\tlMaxM{\tlM}\xdef\tlLabMT{\tlT}\xdef\tlLabMY{\tlc}\fi
  \pgfmathtruncatemacro\tlNew{\tlS>\tlMaxS}\ifnum\tlNew=1
    \pgfmathsetmacro\tlc{\tlS/2}\xdef\tlMaxS{\tlS}\xdef\tlLabST{\tlT}\xdef\tlLabSY{\tlc}\fi
}
\tlCloseSeg{\tlSegA}{\tlTmax}{\tlSegK}
\xdef\tlSegs{\tlSegs\tlSegA/\tlTmax/\tlSegK}
\def\tlBand#1#2{%
  \tlRow{#1}%
  \ifcase#2 \edef\tlBW{\tlF}\pgfmathsetmacro\tlBC{\tlS+\tlM+\tlF/2}%
  \or\edef\tlBW{\tlM}\pgfmathsetmacro\tlBC{\tlS+\tlM/2}%
  \or\edef\tlBW{\tlS}\pgfmathsetmacro\tlBC{\tlS/2}\fi}
\def\tlLabelAt#1#2{%
  \edef\tlRunOld{\csname\tlRunName{#1}\endcsname}\expandafter\tlRunParse\tlRunOld\relax
  \ifdim\tlRunL pt>0.99pt
    \xdef\tlBestW{-1}%
    \foreach \tlj in {0,...,8}{%
      \pgfmathsetmacro\tlt{\tlRunA+\tlRunL*(0.15+0.7*\tlj/8)}%
      \pgfmathtruncatemacro\tlr{max(2,min(\tlLast-2,round((\tlt-\tlTmin)/\tlDt)))}%
      \pgfmathtruncatemacro\tlra{\tlr-2}\pgfmathtruncatemacro\tlrb{\tlr+2}%
      \tlBand{\tlra}{#1}\let\tlWa\tlBW\tlBand{\tlrb}{#1}\let\tlWb\tlBW\tlBand{\tlr}{#1}%
      \pgfmathsetmacro\tlWm{(\tlWa+\tlWb+\tlBW)/3}%
      \pgfmathtruncatemacro\tlBetter{\tlWm>\tlBestW}%
      \ifnum\tlBetter=1 \xdef\tlBestW{\tlWm}\xdef\tlBestT{\tlt}\xdef\tlBestY{\tlBC}\fi}%
    \expandafter\xdef\csname tlLab#2T\endcsname{\tlBestT}\expandafter\xdef\csname tlLab#2Y\endcsname{\tlBestY}%
  \fi}
\tlLabelAt{0}{F}\tlLabelAt{1}{M}\tlLabelAt{2}{S}
\ifdefined\tlShiftF\else\def\tlShiftF{0}\fi
\ifdefined\tlShiftM\else\def\tlShiftM{0}\fi
\ifdefined\tlShiftS\else\def\tlShiftS{0}\fi
\begin{tikzpicture}[x=1cm, y=1cm, font=\scriptsize]
  \node[rotate=90, text=palSlate] at (0.42,\tlFY+0.5*\tlFH) {camera};
  \node[rotate=90, text=palSlate] at (0.42,{(\tlPYa+\tlPYb)/2}) {scores};
  \node[anchor=east, font=\tiny, text=palSlate, inner sep=0pt] at (\tlG-0.06,{(\tlSYa+\tlSYb)/2}) {executed};
  \foreach \fn/\ftime/\flab in \tlFrames {
    \pgfmathsetmacro\fx{\tlG+(\fn-1)*(\tlFW+\tlGap)}
    \begin{scope}
      \clip[rounded corners=1.6pt] (\fx,\tlFY) rectangle ++(\tlFW,\tlFH);
      \node[anchor=south west, inner sep=0pt] at (\fx,\tlFY)
        {\includegraphics[width=\tlFW cm, height=\tlFH cm]{\tlDir/frame_\fn.jpg}};
    \end{scope}
    \draw[palSlate!45, line width=0.3pt, rounded corners=1.6pt] (\fx,\tlFY) rectangle ++(\tlFW,\tlFH);
    \pgfmathtruncatemacro\tlr{max(0,min(\tlLast,round((\ftime-\tlTmin)/\tlDt)))}
    \tlRow{\tlr}
    \fill[tlHyp\tlK, rounded corners=0.25pt] (\fx,\tlFY-0.10) rectangle ++(\tlFW,0.05);
    \node[anchor=north, inner sep=1pt] at (\fx+0.5*\tlFW,\tlFY-0.13)
      {\textcolor{palInk}{\flab}\enspace\textcolor{tlTxt\tlK}{\textbf{\tlName{\tlK}}}};
    \tlX\tlxt{\ftime}
    \draw[tlHyp\tlK, line width=0.5pt] (\fx+0.5*\tlFW,\tlFY-0.47) -- (\tlxt,\tlPYb+0.05);
    \fill[tlHyp\tlK] (\tlxt,\tlPYb+0.05) circle (0.045);
  }
  \begin{scope}
    \clip[rounded corners=1.6pt] (\tlPXa,\tlPYa) rectangle (\tlPXb,\tlPYb);
    \begin{axis}[at={(\tlPXa cm,\tlPYa cm)}, anchor=south west, scale only axis, width=\tlPW cm,
        height=\tlPH cm, xmin=\tlTmin, xmax=\tlTmax, ymin=0, ymax=1, axis lines=none, stack plots=y,
        every axis plot/.append style={draw=none}]
      \addplot[fill=hypSlow!82!white] table[x=t, y=slow] {\tlTable} \closedcycle;
      \addplot[fill=hypMed!82!white]  table[x=t, y=medium] {\tlTable} \closedcycle;
      \addplot[fill=hypFast!82!white] table[x=t, y=fast] {\tlTable} \closedcycle;
    \end{axis}
  \end{scope}
  \foreach \lt/\ly/\lk/\lc/\ls in {\tlLabFT/\tlLabFY/0/white/\tlShiftF, \tlLabMT/\tlLabMY/1/palInk/\tlShiftM,
      \tlLabST/\tlLabSY/2/white/\tlShiftS} {
    \pgfmathsetmacro\lt{max(\tlTmin+0.06*(\tlTmax-\tlTmin), min(\tlTmax-0.06*(\tlTmax-\tlTmin), \lt))+\ls}
    \tlX\tlxl{\lt}
    \node[text=\lc, font=\footnotesize\bfseries] at (\tlxl,{\tlPYa+\ly*\tlPH}) {\tlName{\lk}};
  }
  \begin{scope}
    \clip[rounded corners=0.065cm] (\tlPXa,\tlSYa) rectangle (\tlPXb,\tlSYb);
    \foreach \sa/\sb/\sk in \tlSegs {
      \tlX\tlxa{\sa}\tlX\tlxb{\sb}
      \fill[tlHyp\sk] (\tlxa-0.004,\tlSYa) rectangle (\tlxb+0.004,\tlSYb);
    }
  \end{scope}
  \pgfmathtruncatemacro\tlSpan{floor(\tlTmax-\tlTmin+0.001)}
  \foreach \s in {0,2,...,\tlSpan} {
    \tlX\tlxs{\tlTmin+\s}
    \draw[palSlate!80, line width=0.35pt] (\tlxs,\tlSYa-0.05) -- (\tlxs,\tlSYa-0.11);
    \ifnum\s=0 \def\tlanc{north west}\else\ifnum\s=\tlSpan \def\tlanc{north east}\else\def\tlanc{north}\fi\fi
    \node[anchor=\tlanc, text=palInk!80, inner xsep=0pt, inner ysep=1pt] at (\tlxs,\tlSYa-0.11) {\s\,s};
  }
\end{tikzpicture}
\endgroup

%% file: sec/0_abstract.tex
\suppressfloats[t]

\begin{abstract}
A driving policy must commit to one trajectory at every step, often in
ambiguous scenes where several behaviors are valid (e.g., braking now or a bit later). Most driving vision-language-action models (VLAs) predict this
trajectory directly, imitating one expert per frame. The
alternatives then stay implicit: the model does not compare them before
acting, and its choice cannot be inspected. Prior work makes them explicit only in part.
Chain-of-thought models can reason about alternatives
but still regress a single action.
Anchor-based planners score a large vocabulary of trajectories, fixed offline and identical in every scene.
Diffusion and flow-matching heads sample a learned density with no guarantee of diverse samples or of identifiable modes.
We introduce \ours{}, a driving VLA trained with Multiple
Choice Learning: a short suffix of learnable queries predicts several trajectories in the same forward pass, while a winner-takes-all loss turns them into anchors that adapt to the scene. Scoring queries, read in the same pass, choose the trajectory to execute, for only 4\% more time per step than a single-trajectory model.
Without supervision on their roles, the hypotheses specialize by speed (fast, medium and slow), so the model's alternatives can be named and inspected. On the closed-loop Bench2Drive benchmark, \ours{} reaches the highest driving score and success rate among image-only VLAs. It also generalizes best among image-only methods in Fail2Drive, and transfers zero-shot to real-world scenes reconstructed in AlpaSim, where fine-tuning on real drives improves it further.
Code and checkpoints will be released.
\end{abstract}

%% file: sec/1_intro.tex
\section{Introduction}
\label{sec:intro}

Vision-language-action models (VLAs) built on pretrained multimodal language
models (MLLMs) are now among the strongest closed-loop driving policies~\citep{renz2025simlingo,fu2025orion,zhou2025autovla,linkvla2026}.
Most of these models are trained through imitation learning, i.e., mimicking an expert, typically a human driver or a planning algorithm. For each input frame, the model is supervised with a single expert trajectory, even though many scenes are ambiguous: behind a slow vehicle, the ego car may overtake or wait and at a merge, it may yield or go. Several futures are thus plausible, yet the expert demonstrates only one. Trained to regress this single trajectory, a driving model risks collapsing to a median of the alternatives,
which can even sometimes not be drivable itself~\citep{jaeger2023hidden}.
It also never compares the
alternatives, and its choice cannot be inspected. Several trajectory hypotheses are thus a
means to represent this ambiguity at an intermediate level, before committing to one.

Explicitly representing several possible futures is well established in autonomous driving, notably in motion forecasting~\citep{cui2019multimodal,nayakanti2023wayformer,zhou2023qcnet,xu2025valeo4cast,xu2026ppt}. End-to-end planners typically build a fixed vocabulary of anchor trajectories from expert data, which the planner scores~\citep{chen2024vadv2,li2024hydramdp} or refines into the final decision~\citep{li2025wote,liao2025diffusiondrive,bridgedrive2026}. Such a vocabulary, however, is shared across all scenes: covering every situation in the training set requires either many anchors or coarse ones that must be refined, even though only a few are plausible in any given scene. The few VLAs that predict several trajectories follow the same recipe and refine a fixed set of $k$-means anchors~\citep{anchorvla2026,jiang2025diffvla}. Diffusion and flow-matching heads instead keep the alternatives implicit, with no diversity guarantee and no way to identify which mode a sample belongs to~\citep{liao2025diffusiondrive}. Chain-of-thought reasoning lets a VLA consider alternatives in text~\citep{zeng2025futuresightdrive,peng2025cfvlanvidia,tan2025lcdrivenvidia}, but rationales are costly to decode at every step, and the action head still regresses a single future.

In this work, we let the VLA predict a few explicit alternatives directly, each placed for the current scene. As only a few futures are plausible in a given scene, and as the VLA already conditions its outputs on the scene, it does not need a large vocabulary meant to cover all possibilities. We achieve this through multiple choice learning (MCL)~\citep{guzman2012mcl,lee2016smcl}. Our model, coined \ours{}, predicts $K$ alternative trajectories (\emph{hypotheses}), each regressed from its own set of learned query tokens appended to the VLA's input, so that all $K$ hypotheses are obtained in a single forward pass, without extra decoding.
The hypotheses are trained with a winner-takes-all (WTA) loss: for each sample, only the hypothesis closest to the expert trajectory receives the gradient. The hypotheses thus become adaptive anchors that the scene places. Each one specializes on a different kind of behavior, which can be inspected directly since the hypotheses are explicit trajectories (\autoref{fig:teaser}).

Several explicit hypotheses require committing to one single trajectory at each step. In most steps, several hypotheses are acceptable, since they represent the ambiguity of the scene. The choice mostly matters at critical moments, when one of them becomes unsafe or too cautious, leading to compounding mistakes in a closed loop setting. To this end, we design a simple scoring module integrated into the VLA, which rates all hypotheses within the same forward pass, adding no extra decoding at inference, and which is trained jointly with the hypotheses. We further observe that, once the model drives on its own, the hypotheses often contain a safe alternative to a failing executed one. We therefore post-train the scorer alone on the model's own closed-loop data, by using a privileged expert to label its hypotheses at critical moments, such as before a collision. Since the hypotheses themselves are unmodified, this only changes the executed one, while further improving closed-loop driving.

We evaluate \ours{} in closed loop on Bench2Drive~\citep{jia2024bench2drive}, on Fail2Drive~\citep{fail2drive}, a generalization test, and on real-world scenes reconstructed in
AlpaSim~\citep{nvidia2025alpasim}. From a single front camera, it reaches the highest driving score and success rate
among image-only VLAs on Bench2Drive and is the best image-only method on the out-of-distribution routes of
Fail2Drive. Trained in CARLA~\citep{carla} only, it transfers zero-shot to AlpaSim, already above all reference methods on
its Physical AI (PAI) scenes~\citep{nvidia2025physicalainurec}. Once fine-tuned on real drives, it reaches the
highest score on both AlpaSim's nuPlan and PAI scenes.

In summary, our contributions are as follows:
\begin{itemize}
    \item We introduce \ours{}, a driving VLA that predicts several trajectories with multiple choice learning and executes one, chosen in the same forward pass by an integrated scorer that we post-train on-policy, on the model's own drives.
    \item Through ablations, we identify an effective and efficient design for multi-hypothesis VLAs. Without supervision on their roles, the hypotheses specialize by speed, so the model's alternatives, and its choice among them, can be named and inspected.
    \item \ours{} reaches state-of-the-art results among image-only methods on Bench2Drive and on the out-of-distribution routes of Fail2Drive, as well as the highest score in the real-world scenes of AlpaSim, once fine-tuned on real drives.
\end{itemize}

%% file: sec/2_related_works.tex
\section{Related work}
\label{sec:related}
\input{figures/overview}

\paragraph{Multi-hypothesis planning.}
End-to-end planners commonly represent multiple plausible futures by anchoring predictions to a fixed set of trajectory modes, typically obtained by $k$-means clustering of training trajectories. Vocabulary-based methods reduce planning to scoring such anchors, either by direct classification over many anchors~\citep{chen2024vadv2}, through metric-specific scoring heads distilled from a rule-based evaluator~\citep{li2024hydramdp}, or with a bird's-eye-view world model and simulated rewards~\citep{li2025wote}. In all cases, the modes are identical in every scene and the network only re-weights them.
Generative planners instead refine anchors through diffusion~\citep{chi2023diffusionpolicy,liao2025diffusiondrive,bridgedrive2026} or condition flow matching on a predicted goal~\citep{xing2025goalflow}. Although these methods output several hypotheses, supervision is assigned by anchor rather than by prediction: DiffusionDrive~\citep{liao2025diffusiondrive} applies its reconstruction loss only to the trajectory denoised from the anchor nearest to the ground truth, and CarPlanner~\citep{cheng2025carplanner} likewise supervises only the trajectory generated for the mode that contains the ground truth.
The partition of the output space is thus fixed before training rather than learned. In this work, similarly to DrivoR~\citep{kirby2026driving}, we instead learn this partition, which is conditioned on the scene and co-evolves with training.

\paragraph{Vision-Language-Action models.}

A growing line of work replaces dedicated driving planners with Vision-Language-Action models, which extend pretrained VLMs to directly output actions, leveraging the perception and reasoning abilities of foundation models for driving. These models differ mainly in their action head, ranging from generative planners conditioned on a planning token~\citep{fu2025orion} or on VLM features~\citep{li2025recogdrive} to action tokens within the language vocabulary~\citep{zhou2025autovla}. SimLingo~\citep{renz2025simlingo} instead uses a regression head on learned queries, and follow-up works improve on it by learning from takeover events~\citep{gao2026takevla}, strengthening language--action alignment by predicting each waypoint as a smoothed categorical distribution over discretized action tokens~\citep{linkvla2026}, or revisiting the need for language prediction~\citep{oksuz2026fivevla, blue2026}. However, all of these works predict a single trajectory per scene, implicitly assuming a unimodal future. Closest to our work, AnchorVLA~\citep{anchorvla2026} and DiffVLA~\citep{jiang2025diffvla} produce multiple hypotheses by refining $k$-means anchors, while DriveMoE~\citep{yang2025drivemoe} and DAP~\citep{dap2025} specialize \emph{parameters} by routing on the input. In contrast, we specialize \emph{outputs} toward multiple hypotheses, making the predicted modes directly interpretable.

\paragraph{Multiple choice learning.}
Multiple choice learning (MCL) is a framework for learning $K$ predictors, or hypotheses, that produce a set of diverse outputs for the same input \citep{guzman2012mcl,guzman2014dmcl,lee2016smcl}. The hypotheses are trained with a winner-takes-all objective, or one of its relaxations~\citep{rupprecht2017mhp,makansi2019ewta,perera2024amcl}, in which they compete for each target. Only the best hypothesis receives the loss, so that each predictor specializes on a region of the output space. This can be interpreted as a Voronoi quantization of the output space~\citep{rupprecht2017mhp} and as a form of conditional density estimation~\citep{letzelter2024wta}.
MCL has been successfully applied to
motion forecasting~\citep{xu2025awtaforecast}, audio source localization~\citep{letzelter2023rmcl} and captioning~\citep{letz2026mcllora}, where the full set of hypotheses is evaluated and no single output needs to be selected. Closed-loop driving, by contrast, requires committing to one trajectory at every step. In this work, we instantiate MCL in driving VLAs, with an integrated scorer that selects which hypothesis to execute.

%% file: figures/overview.tex
\colorlet{ovFast}{hypFast}
\colorlet{ovSlow}{hypSlow}
\colorlet{ovMed}{hypMed}
\definecolor{ovSky}{HTML}{E3F1FB}
\tikzset{ovflame/.pic={
  \fill[palFlame, draw=palFlame!70!black, line width=0.2pt] (0,0) .. controls (-0.11,0) and (-0.13,0.09) .. (-0.08,0.17)
    .. controls (-0.06,0.21) and (-0.07,0.25) .. (-0.05,0.29) .. controls (-0.02,0.24) and (0,0.22) .. (0.02,0.2)
    .. controls (0.03,0.26) and (0.06,0.3) .. (0.07,0.34) .. controls (0.12,0.25) and (0.13,0.15) .. (0.1,0.07)
    .. controls (0.08,0.02) and (0.04,0) .. (0,0) -- cycle;
  \fill[palFlameCore] (0.01,0.02) .. controls (-0.05,0.02) and (-0.06,0.08) .. (-0.03,0.13)
    .. controls (-0.01,0.16) and (0.01,0.18) .. (0.02,0.22) .. controls (0.05,0.17) and (0.07,0.11) .. (0.05,0.06)
    .. controls (0.04,0.03) and (0.03,0.02) .. (0.01,0.02) -- cycle;
}}
\begin{figure*}[t]
  \centering
  \begin{tikzpicture}[x=1cm, y=1cm, font=\scriptsize,
      tok/.style={draw=palSlate!85, line width=0.3pt, minimum size=2.6mm, inner sep=0pt, outer sep=0pt},
      mlp/.style={trapezium, trapezium angle=65, trapezium stretches=true, draw=palSlate, fill=palSlate!8,
        line width=0.4pt, minimum width=7.5mm, minimum height=3.6mm, inner sep=0.5pt},
      arr/.style={-{Stealth[length=1.3mm, width=1.1mm]}, line width=0.45pt, palInk!80},
      brc/.style={decorate, decoration={brace, amplitude=3pt, mirror, raise=1pt}, line width=0.4pt, palSlate},
      lab/.style={align=center, inner sep=1pt},
    ]
    \node[inner sep=0pt, anchor=south west] (cam) at (0.1,3.67)
      {\includegraphics[width=2.65cm, height=1.5cm]{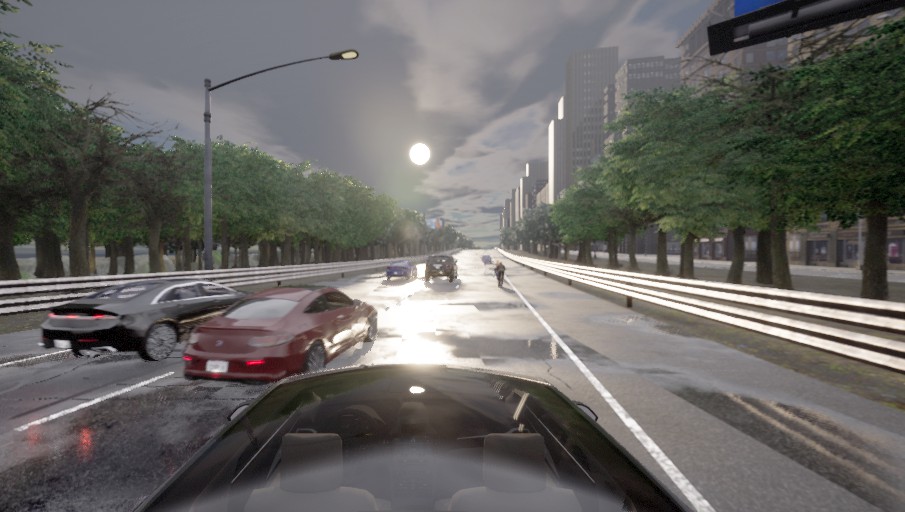}};
    \draw[palSlate!80, line width=0.4pt] (cam.south west) rectangle (cam.north east);
    \node[lab, anchor=south] at (1.425, 5.20) {front camera image};
    \node[draw=palSlate, fill=palSlate!8, rounded corners=2pt, minimum width=23mm, minimum height=4.6mm, inner sep=1pt, inner ysep=2.2pt,
      align=center] (enc) at (1.425, 1.98) {FastViTHD encoder\\+ MLP projector};
    \draw[arr] (1.425, 3.65) -- (enc.north);
    \draw[arr] (enc.east) -- (3.0, 1.98);
    \pic[scale=0.8] at ([xshift=0.6mm, yshift=-1.0mm]enc.north east) {ovflame};
    \foreach \i in {0,...,3} \node[tok, fill=palSlate!40] at ({3.18+0.32*\i}, 1.98) {};
    \foreach \i in {0,1}     \node[tok, fill=palSlate!12] at ({4.56+0.32*\i}, 1.98) {};
    \foreach \i in {0,1}     \node[tok, fill=palSlate!12] at ({5.30+0.32*\i}, 1.98) {};
    \foreach \i in {0,...,2} \node[tok, fill=palSlate!12] at ({6.16+0.32*\i}, 1.98) {};
    \node[lab, anchor=north] at (3.66, 1.79) {vision\\tokens};
    \node[draw=palSlate!80, fill=palSlate!8, rounded corners=1.5pt, minimum width=25.6mm, minimum height=2.2mm, inner sep=0pt,
      font=\tiny] at (5.68, 1.66) {Qwen2 tokenizer};
    \node[lab, anchor=north, text height=0.7em] at (4.72, 1.52) {speed};
    \node[lab, anchor=north, text height=0.7em] at (5.42, 1.52) {target};
    \node[lab, anchor=north, text height=0.7em] at (6.48, 1.52) {instruction};
    \draw[brc] (3.05, 1.19) -- (6.93, 1.19) node[midway, below=4pt, lab, text=black] {prompt $\mathbf{x}$};
    \node[tok, fill=white, dash pattern=on 0.9pt off 0.6pt] at (7.42, 1.98) {};
    \node[inner sep=0pt] at (7.79, 1.98) {$\cdots$};
    \node[tok, fill=white, dash pattern=on 0.9pt off 0.6pt] at (8.16, 1.98) {};
    \node[lab, anchor=north] at (7.79, 1.79) {optional\\CoT};
    \draw[palInk!70, fill=palSlate!7, rounded corners=3pt, line width=0.5pt] (3.0, 2.2) rectangle (17.1, 3.08);
    \node[anchor=west, font=\footnotesize] at (3.15, 2.64) {\textbf{Qwen2-0.5B}};
    \pic[scale=0.8] at (3.02, 2.97) {ovflame};
    \node[anchor=west, inner sep=0pt, text=palFlame!75!black] at (3.13, 3.19) {LoRA};
    \draw[palInk!70, line width=0.4pt, {Bar[width=1.6mm]}-{Bar[width=1.6mm]}] (8.6, 2.64) -- (17.0, 2.64)
      node[midway, fill=palSlate!7, inner sep=2pt, font=\footnotesize] {single forward pass};
    \foreach \lft/\col/\k in {8.6/ovFast/1, 10.9/ovSlow/2, 13.45/ovMed/K} {
      \foreach \yy/\shade in {1.98/35, 3.29/85} {
        \foreach \x in {0.10,0.42,1.04} \node[tok, fill=\col!\shade] at ({\lft+\x}, \yy) {};
        \node[inner sep=0pt] at ({\lft+0.73}, \yy) {$\cdots$};
        \foreach \x in {1.50,1.82}      \node[tok, fill=\col!\shade] at ({\lft+\x}, \yy) {};
      }
      \node[lab, anchor=north] at ({\lft+0.975}, 1.79) {$\mathbf{Q}_{\k}$};
      \node[mlp, font=\tiny, minimum width=9.6mm] (r\k) at ({\lft+0.57}, 3.99) {path MLP};
      \node[mlp, font=\tiny, minimum width=9.6mm] (s\k) at ({\lft+1.66}, 3.99) {speed MLP};
      \foreach \x in {0.10,0.42,1.04,1.50,1.82} \draw[palSlate, line width=0.35pt] ({\lft+\x}, 3.42) -- ({\lft+\x}, 3.5);
      \draw[palSlate, line width=0.35pt] ({\lft+0.10}, 3.5) -- ({\lft+1.04}, 3.5) ({\lft+1.50}, 3.5) -- ({\lft+1.82}, 3.5);
      \draw[arr] ({\lft+0.57}, 3.5) -- (r\k.south);
      \draw[arr] ({\lft+1.66}, 3.5) -- (s\k.south);
      \pic[scale=0.5] at ([xshift=0.5mm, yshift=-1.0mm]r\k.top right corner) {ovflame};
      \pic[scale=0.5] at ([xshift=0.5mm, yshift=-1.0mm]s\k.top right corner) {ovflame};
      \begin{scope}[shift={({\lft-0.02}, 4.57)}]
        \draw[palSlate!35, line width=0.4pt] (0,0.2) -- (1.99,0.2) (0,0.8) -- (1.99,0.8);
        \fill[palInk] (0.1,0.42) -- (0.3,0.5) -- (0.1,0.58) -- cycle;
        \node[anchor=north west, inner sep=1.5pt] at (0, 1.0) {$\hat{\mathbf{y}}_{\k}$};
        \draw[palSlate!70, line width=0.4pt, rounded corners=2pt] (0,0) rectangle (1.99,1.0);
      \end{scope}
      \draw[arr] (r\k.north) -- ({\lft+0.57}, 4.55) node[midway, right, inner sep=1pt] (rl\k) {$\hat{\mathbf{r}}_{\k}$};
      \draw[arr] (s\k.north) -- ({\lft+1.66}, 4.55) node[midway, right, inner sep=1pt] (sl\k) {$\hat{\mathbf{s}}_{\k}$};
      \draw[\col, line width=0.9pt, opacity=0.5] ([xshift=0.4mm]rl\k.east) -- ++(0.24,0);
      \foreach \d in {0.06,0.15,0.24} \fill[\col, draw=white, line width=0.2pt] ([xshift=0.4mm]sl\k.east) ++(\d,0) circle (0.042);
    }
    \begin{scope}[shift={(8.58, 4.57)}]
      \draw[ovFast, line width=0.9pt, opacity=0.5] (0.300,0.500) -- (0.379,0.498) -- (0.458,0.504) -- (0.535,0.528) -- (0.611,0.554) -- (0.687,0.587) -- (0.763,0.607) -- (0.841,0.626) -- (0.919,0.621) -- (0.998,0.607) -- (1.076,0.590) -- (1.154,0.574) -- (1.233,0.558) -- (1.310,0.540) -- (1.389,0.524) -- (1.467,0.507) -- (1.546,0.493) -- (1.625,0.478) -- (1.704,0.464) -- (1.782,0.450);
      \foreach \p in {(0.327,0.510), (0.382,0.521), (0.474,0.544), (0.584,0.570), (0.722,0.592), (0.887,0.597), (1.086,0.577), (1.298,0.542), (1.522,0.504), (1.735,0.464)}
        \fill[ovFast, draw=white, line width=0.2pt] \p circle (0.045);
    \end{scope}
    \begin{scope}[shift={(10.88, 4.57)}]
      \draw[ovSlow, line width=0.9pt, opacity=0.5] (0.300,0.500) -- (0.379,0.500) -- (0.458,0.514) -- (0.535,0.535) -- (0.610,0.563) -- (0.684,0.589) -- (0.760,0.614) -- (0.837,0.634) -- (0.916,0.633) -- (0.994,0.618) -- (1.072,0.601) -- (1.150,0.585) -- (1.229,0.569) -- (1.307,0.554) -- (1.385,0.538) -- (1.464,0.522) -- (1.542,0.507) -- (1.622,0.492) -- (1.700,0.477) -- (1.778,0.462);
      \foreach \p in {(0.333,0.507), (0.374,0.516), (0.410,0.522), (0.427,0.525), (0.434,0.524), (0.437,0.524), (0.436,0.526), (0.433,0.524), (0.434,0.525), (0.435,0.524)}
        \fill[ovSlow, draw=white, line width=0.2pt] \p circle (0.045);
    \end{scope}
    \begin{scope}[shift={(13.43, 4.57)}]
      \draw[ovMed, line width=0.9pt, opacity=0.5] (0.300,0.500) -- (0.380,0.496) -- (0.459,0.498) -- (0.538,0.514) -- (0.613,0.543) -- (0.689,0.572) -- (0.765,0.598) -- (0.842,0.617) -- (0.919,0.622) -- (0.998,0.607) -- (1.076,0.590) -- (1.154,0.573) -- (1.233,0.556) -- (1.310,0.539) -- (1.390,0.524) -- (1.468,0.508) -- (1.547,0.491) -- (1.625,0.476) -- (1.704,0.462) -- (1.782,0.446);
      \foreach \p in {(0.323,0.504), (0.377,0.513), (0.450,0.534), (0.528,0.559), (0.596,0.578), (0.637,0.585), (0.674,0.590), (0.678,0.597), (0.691,0.605), (0.703,0.608)}
        \fill[ovMed, draw=white, line width=0.2pt] \p circle (0.045);
    \end{scope}
    \foreach \xx/\yy in {13.15/1.98, 13.15/3.29, 13.3/3.99, 13.15/5.07} \node[inner sep=0pt] at (\xx, \yy) {$\cdots$};
    \draw[brc] (8.6, 1.19) -- (15.4, 1.19) node[midway, below=4pt, lab, text=black] (qlab)
      {$K$ blocks of $S\!=\!30$ learned queries (20 route, 10 speed)};
    \pic[scale=0.8] at ([xshift=1.2mm, yshift=-1.3mm]qlab.east) {ovflame};
    \foreach \yy/\shade in {1.98/45, 3.29/85} {
      \foreach \i in {0,1} \node[tok, fill=palInk!\shade] at ({15.89+0.32*\i}, \yy) {};
      \node[inner sep=0pt] at (16.535, \yy) {$\cdots$};
      \node[tok, fill=palInk!\shade] at (16.86, \yy) {};
    }
    \node[lab, anchor=north] (slab) at (16.37, 1.79) {$n$ scoring\\queries};
    \pic[scale=0.8] at ([xshift=1.2mm, yshift=-1.3mm]slab.east) {ovflame};
    \node[mlp, minimum width=12.5mm] (zk) at (16.37, 3.99) {$K$ MLPs};
    \pic[scale=0.5] at ([xshift=0.5mm, yshift=-1.0mm]zk.top right corner) {ovflame};
    \foreach \xx in {15.89, 16.21, 16.86} \draw[palSlate, line width=0.35pt] (\xx, 3.42) -- (\xx, 3.5);
    \draw[palSlate, line width=0.35pt] (15.89, 3.5) -- (16.86, 3.5);
    \draw[arr] (16.37, 3.5) -- (zk.south) node[midway, right, inner sep=1.5pt, font=\tiny, text=palInk!80] {mean pool};
    \draw[arr] (zk.north) -- (16.37, 4.55) node[midway, right, inner sep=1pt] {$\mathbf{z}$};
    \draw[palSlate, line width=0.4pt] (15.72, 4.57) -- (17.0, 4.57);
    \foreach \xx/\col/\h in {15.97/ovFast/0.15, 16.37/ovSlow/0.885, 16.77/ovMed/0.465}
      \fill[\col] ({\xx-0.14}, 4.57) rectangle ({\xx+0.14}, {4.57+\h});
    \draw[palInk, line width=0.8pt] (16.23, 4.57) rectangle (16.51, 5.455);
    \draw[palInk, line width=1.1pt, rounded corners=2pt] (10.88, 4.57) rectangle (12.87, 5.57);
    \draw[arr, palInk] (16.37, 5.48) -- (16.37, 5.97) -- (11.875, 5.97) -- (11.875, 5.60);
    \node[lab, anchor=south] at (14.12, 5.97) {execute $\hat{\mathbf{y}}_{k^\star}$, \;$k^\star\!=\!\arg\max_k z_k$};
    \node[fill=palSlate!8, rounded corners=3pt, text width=48mm, align=left, inner sep=4pt, anchor=north west]
      at (3.05, 5.57) {\textbf{Training.} Each plan $\hat{\mathbf{y}}_k\!=\!(\hat{\mathbf{r}}_k,\hat{\mathbf{s}}_k)$ is
      compared with the expert plan $\mathbf{y}$. Only the closest one, the winner, receives the gradient (WTA,
      \autoref{eq:wta}). The scorer learns to predict the winner from $\mathbf{z}$ (cross-entropy, \autoref{eq:total}).};
  \end{tikzpicture}
  \caption{\textbf{Overview of \ours{}.} The prompt $\mathbf{x}$ holds the vision tokens of the front camera image
    and the text tokens of the ego speed, navigation target and driving
    instruction.
    $K$ blocks of $S\!=\!30$ learned queries
    $\mathbf{Q}_1,\dots,\mathbf{Q}_K$ (here $K\!=\!3$) and $n$ scoring queries are appended to it, after an
    optional chain of thought (CoT). The LLM then processes all the queries in a single
    forward pass.
    Each query block has its own pair of MLPs: the path MLP decodes the outputs of its 20 route queries
    into a geometric path $\hat{\mathbf{r}}_k$, and the speed MLP decodes the outputs of its 10 speed
    queries into a temporal trajectory $\hat{\mathbf{s}}_k$.
    Both are drawn in bird's-eye view as a line and
    dots. The three hypotheses shown
    differ mostly in speed (fast, slow,
    medium). The outputs of the scoring
    queries are mean-pooled into one vector, from which $K$ MLPs give the logits $\mathbf{z}$ (bars: their softmax), and the hypothesis $k^\star\!=\!\arg\max_k z_k$,
    outlined, is executed. Flames mark trained modules (the LLM through LoRA~\citep{lora}).}
  \label{fig:overview}
\end{figure*}

%% file: sec/3_method.tex
\section{Method}
\label{sec:method}

\subsection{Base model}
\label{sec:prelim}

We consider a base single-hypothesis model that, similarly to SimLingo \citep{renz2025simlingo}, is built on an MLLM-based planner, where the front camera image is encoded by
a ViT-based model and projected into the token space of an LLM. The input prompt $\mathbf{x}$ is the token sequence holding the vision tokens, the ego speed,
the navigation target and the driving instruction.
We use the training tasks of SimLingo \citep{renz2025simlingo} that include language supervision before regressing trajectories.
The model first decodes a short phrase $\mathbf{c}$ that depends on the task.
A block of $S$ learned queries
$\mathbf{Q}\!\in\!\mathbb{R}^{S\times d}$, with $d$ the hidden size of the LLM, is appended after the prompt and language tokens, and two
MLPs decode their output states into a geometric path $\hat{\mathbf{r}}$ and a temporal trajectory $\hat{\mathbf{s}}$.
The weights of the ViT, LoRA adapter~\citep{lora} on the LLM backbone, queries, and decoders are optimized
to minimize:
\begin{equation}
  \mathcal{L}(\hat{\mathbf{y}},\mathbf{y}) =
  \ell_1(\hat{\mathbf{r}},\mathbf{r}) +
  \ell_1(\hat{\mathbf{s}},\mathbf{s}) +
  \ell_\textit{lang}(\mathbf{c}),
  \label{eq:base_loss}
\end{equation}
with $\ell_1$ the smooth-$\ell_1$ loss averaged over waypoints, $\ell_\textit{lang}$ the next-token cross-entropy over the tokens of $\mathbf{c}$, $\hat{\mathbf{y}}\!=\!(\hat{\mathbf{r}},\hat{\mathbf{s}})$ the prediction and $\mathbf{y}\!=\!(\mathbf{r},\mathbf{s})$ the expert plan. While
$\mathbf{c}$ is decoded autoregressively, the queries produce the whole plan in a single forward pass.
More details are given in \autoref{sec:supp_model}.

\subsection{\texorpdfstring{Multiple choice learning}{Multiple choice learning} in a driving VLA}
\label{sec:mcl}
We now describe how we extend a single-trajectory VLA planner to predict multiple hypotheses.

\paragraph{Duplicating trajectory heads and queries.}
We duplicate the trajectory query block $\mathbf{Q}$ into $K$ blocks $\mathbf{Q}_1,\dots,\mathbf{Q}_K$ and
the trajectory decoder pair into $K$ decoder pairs, so that hypothesis $k$ predicts
$\hat{\mathbf{y}}_k\!=\!(\hat{\mathbf{r}}_k,\hat{\mathbf{s}}_k)$. The suffix
size becomes $K \times S$ tokens.
Yet, all hypotheses come out of the same forward pass, as shown in
\autoref{fig:overview}. The blocks follow one another under the
attention of the LLM, so block $k$ also attends to the blocks before it.

\paragraph{Learning anchors via winner-takes-all (WTA).}

With $\mathcal{L}_k\!=\!\mathcal{L}(\hat{\mathbf{y}}_k,\mathbf{y})$, we
minimize the winner-takes-all loss:
\begin{equation}
  \mathcal{L}_{\text{WTA}} = \sum_{k=1}^{K} w_k\,\mathcal{L}_k,
  \qquad
  w_k = \mathds{1}\!\left[k = \textstyle\arg\min_j \mathcal{L}_j\right].
  \label{eq:wta}
\end{equation}
Only the hypothesis closest to the expert, the winner, receives the loss of the
sample. The other hypotheses still change indirectly, through the weights they
share with the winner: the ViT, the LLM and, under causal attention, the query
blocks before it.
In the training set, similar scenes can have different expert futures, e.g., the
expert brakes in one and keeps its speed in another. A single hypothesis trained
with \autoref{eq:base_loss} predicts a compromise between them, such as a mild
slowdown, that matches none of them. With WTA, each hypothesis is fitted only to
the futures it wins, so the $K$ hypotheses spread out to cover these futures
\citep{rupprecht2017mhp,letzelter2024wta}.

Anchor-based planners also cover several futures, with a fixed vocabulary
obtained by $k$-means on all the expert trajectories of the training set. This
vocabulary must cover every scene at once, hence its size (up to \num{8192} anchors in
Hydra-MDP~\citep{li2024hydramdp}). With WTA, the model learns to place its $K$
hypotheses in each scene, so a few suffice. The query blocks are fixed
embeddings, but their outputs depend on the scene: they generate scene-dependent
anchors.

\paragraph{Integrated scoring through learnable queries.}
\label{sec:scorer}

Since the ego vehicle can only execute one trajectory at each step, \ours{} must also decide which of the $K$ hypotheses to act on, which we address with a scorer built into the VLA itself.
Specifically, we append $n$ learned scoring queries after the hypotheses.
Under the causal attention of the LLM, these queries attend to the prompt and to
\emph{all} $K$ blocks, while no
hypothesis attends to them.
The scoring loss still reaches the hypotheses through backpropagation to query blocks and the MLLM backbone.
The $n$ outputs are averaged
into one vector, from which
each of the $K$ MLP heads produces a single logit, concatenated into $\mathbf{z}\!\in\!\mathbb{R}^K$.
We use the cross-entropy (CE) loss as the scoring supervision, comparing $\mathbf{z}$ against a one-hot vector, with 1 in the WTA winner's index.
We define the total loss as the following sum:
\begin{equation}
  \mathcal{L}_{\text{total}} = \mathcal{L}_{\text{WTA}} + \lambda\,
  \mathrm{CE}\big(\mathbf{z},\, \textstyle\arg\min_k \mathcal{L}_k\big).
  \label{eq:total}
\end{equation}
The weight $\lambda\!=\!1$ balances the two terms.
At inference, \ours{} executes $\hat{\mathbf{y}}_{k^\star}$, with $k^\star\!=\!\arg\max_k z_k$.

\subsection{Post-training the scorer on closed-loop failures}
\label{sec:posttrain}
In off-policy imitation learning, the expert demonstrations teach the scorer (\autoref{sec:scorer}) which hypothesis is closest to the expert, in the states the expert visits. On-policy in closed loop, \ours{} drives itself out of the training distribution \cite{ross2011reductionimitationlearningstructured}. The other hypotheses then offer plausibly safe alternatives: with privileged
information, selecting among the hypotheses drives better than the learned
scorer (see~\autoref{sec:supp_abl_scorer}). This presents a natural post-training target on the model's on-policy data, training to select a safe alternative where the executed hypothesis fails.

To do so, we first use \ours{} to drive training routes in closed loop. At every step, a
privileged expert, i.e., a rule-based planner that reads the simulator state
\citep{beisswenger2024pdmlite,nguyen2026lead}, labels each hypothesis (executed
or not): whether it is safe, and the speed the expert would drive at.
We target two on-policy events to receive expert re-labeling: just before collisions, and stand-stills on a free road. On these frames the scorer is trained to select the
hypothesis that is safe and closest to the expert's speed. On all other frames,
it learns to reproduce the scores it gave while driving, so post-training
changes its choices mainly where a failure occurs. Off-policy expert frames are mixed
into every batch, so that the scorer keeps its behavior on the training distribution.
Only the scorer heads and the scoring queries are trained in this stage. Since no hypothesis
attends to the scoring queries (\autoref{sec:scorer}), the $K$ hypotheses do not
change: post-training only affects \emph{which} one is executed. More details in \autoref{sec:supp_posttrain_impl}.

%% file: sec/4_experiments.tex
\section{Experiments}
\label{sec:experiments}

\input{tables/B2D_scores}

\subsection{Experimental setting}
\label{subsec:setting}

\paragraph{Benchmarks.}
We evaluate \ours{} on standard closed-loop benchmarks. Bench2Drive~\citep{jia2024bench2drive} consists of 220 short routes in CARLA~\citep{carla}, one
safety-critical scenario each, with 44 scenario types. We report the driving score
(DS), the mean over routes of the route completion multiplied by a
coefficient, that decreases at each
infraction (collision, red light, route deviation, \etc), and the success rate (SR), the fraction of routes completed
without any infraction other than driving below the speed of surrounding
traffic.
Fail2Drive \citep{fail2drive} tests generalization: each of its 100
in-distribution routes, built from known CARLA scenarios, has a modified
generalization twin (e.g., an animal crossing the road instead of a pedestrian). On Fail2Drive, we also report the harmonic mean (HM) of
DS and SR.

\vspace{4pt}
\noindent{\textbf{Model.}}
\label{sec:backbone}
We adopt FastVLM-0.5B~\citep{Vasu_2025} as the MLLM backbone due to its efficiency.
The language model is fine-tuned with LoRA~\citep{lora}, while the
vision encoder, its projector, the trajectory and scoring queries and decoding MLPs are fully
trained, for a total of 150\,M trainable parameters.
Training and evaluation protocols are detailed in \autoref{sec:supp_eval_protocol}.
\vspace{5pt}

\noindent{\textbf{Training data.}}
\label{sec:data}
We use SimLingo's dataset~\citep{renz2025simlingo} of ${\sim}$15k~routes, 2.04\,M
frames, where the data is collected using the PDM-Lite rule-based agent~\citep{beisswenger2024pdmlite}. The dataset encompasses different training tasks (driving, commentary, VQA, dreamer)~\citep{renz2025simlingo}.
We add data to the driving task with ${\sim}$9k~routes (1.04\,M frames) that we collect with the LEAD
rule-based agent~\citep{nguyen2026lead}.
In both sources, we only keep routes completed without infractions. Moreover, half of
the images come from a laterally shifted and rotated camera, to supervise on recovery from deviations, as in~\citep{jaeger2023hidden,renz2024carllava,renz2025simlingo}.

\vspace{5pt}
\noindent{\textbf{On-policy post-training.}}
For the post-training of \autoref{sec:posttrain}, a trained \ours{} (second row and column,
\autoref{tab:supp_backbone_variant}) drives 400 CARLA routes that are part of the SimLingo training set,
with 5
seeds each to collect a total of \SI{29}{\hour} of on-policy driving. During post-training, we follow \cite{liu2025takeadpreferencebasedpostoptimizationendtoend} and mix batches of on-policy data and offline frames from our training set at a 1:3 ratio. The trained
modules, the scorer heads and the scoring queries, amount to \SI{0.11}{\percent} of
the model’s 644\,M parameters.
We give further details on the collected data and post-training supervision in~\autoref{sec:supp_posttrain_impl}.

\subsection{Main results}
\label{subsec:results}
\input{tables/F2D_scores}

\paragraph{State-of-the-art driving from a single camera.}

We present the results on Bench2Drive in \autoref{tab:bench2drive}, comparing \ours{} with privileged expert drivers, planners that use LiDAR or radar, and image-only VLAs, including multi-camera ones. Among image-only VLAs, \ours{} achieves both the highest driving score (92.59) and success rate (80.76), improving on the previous best results of LinkVLA by 1.6 DS and of AnchorVLA by 3.5 SR. Notably, AnchorVLA also predicts multiple hypotheses, but from fixed anchors.
Despite relying on a single camera, \ours{} outperforms ORION and its variant, which use six cameras. \ours{} also outperforms TF++, which uses LiDAR, and narrows the gap to the strongest sensor-rich planners. Compared with BridgeDrive, the best method with LiDAR, the gap of image-only VLAs shrinks from 5.3 to 3.8 DS and from 12.0 to 8.5 SR. We provide complete Bench2Drive results in \autoref{sec:supp_b2d_cot}.

\paragraph{Generalization on Fail2Drive.}
In \autoref{tab:fail2drive}, we compare \ours{} with the methods on the public Fail2Drive leaderboard. On in-distribution routes, \ours{} achieves the best driving score and the second-best success rate. On the generalization routes, which contain unseen long-tail scenarios, it outperforms all other image-only methods, reaching 78.5 driving score and 67.0 in success rate. More importantly, \ours{} loses less performance when moving to the unseen scenarios than the strongest competing VLAs: its driving score drops by 9.2\% and its success rate by 19.3\%, compared with drops of 11.3--13.8\% and 24.3--30.6\% for SimLingo, BLUE and SteerVLA. This suggests that \ours{} generalizes more robustly to new situations.

\subsection{Ablation studies}
\label{subsec:ablations}
Here, we ablate multi-hypothesis prediction, extra data, and scorer post-training, then study hypothesis placement and count in the VLA. We report additional comparisons with another MLLM backbone in \autoref{sec:supp_mcl_internvl}.

\paragraph{Contribution of each component.}
\label{sec:abl_backbone}

\input{tables/supp_backbone_variant}
In \autoref{tab:supp_backbone_variant}, we measure the contribution of key components of our method.
Specifically, we analyze the impact of adding LEAD training data to SimLingo's training set in separate rows, while in columns we compare a single-hypothesis model with \ours{}. We also isolate the gains of our scorer post-training in the last row.
Trained on SimLingo and LEAD data, \ours{} improves over the single-hypothesis model (+1.9\,DS, +4.1\,SR, row 2),
and post-training its scorer adds an additional 1.1\,DS and 2.1\,SR.
This second gain is fully integrated to our multi-hypothesis approach. Since post-training only changes the scorer, it is not applicable to a single-hypothesis model.
Finally, against the strongest single-hypothesis model, \ours{} gains
approx. 2.2\,DS and 3\,SR.
Crucially, the LEAD data affect the two models differently.
LEAD being a different expert, it drives about 15\% slower
than SimLingo's expert (PDM-Lite) on the \num{2722} routes driven in both datasets
(see~\autoref{sec:supp_data}).
The demonstrations of the two experts thus disagree for similar scenes, which is exactly what a single
regression averages and what MCL is built for.
As a result, adding this second expert's data lowers the single-hypothesis model by 3.3\,SR, while \ours{}'s performance does not degrade
(+0.2\,DS).
Multiple choice learning thus makes additional data sources usable, when mixing different expert datasets is a natural way to scale the training data of driving VLAs. This result is also a promising avenue when training on real-world data,
collected by different human drivers.

\vspace{-6pt}
\paragraph{Placement of the hypotheses.}
\label{sec:abl_where}

\input{tables/where}

As discussed in \autoref{sec:mcl} we obtain the $K$ hypotheses by duplicating trajectory queries and heads. 
In \autoref{tab:where}, we justify our design by comparing alternative placements of multiple hypotheses in our framework with $K\!=\!3$. Specifically, we consider the output heads, the trajectory queries, the LLM, or a combination of these.
Duplicating both the query blocks and the heads (row 4) gives the best performance on Bench2Drive of +2.1\,DS and
+4.1\,SR above the single-hypothesis model. This comes at the cost of only 4\% more time per step, since all hypotheses come out of the
same pass. We also notice that most of the observed gains come from the queries themselves. Duplicating them alone, with a shared head, already
brings a noticeable boost of the DS (row 3), while duplicating the heads alone brings none (row 2). We attribute this to the query blocks attending to the scene through every LLM layer, letting each hypothesis draw on different evidence, whereas a head only maps its queries' final states to waypoints.
Finally, duplicating the LLM LoRA adapters (last two rows) performs worse, while more than doubling the time per step and adding 35\,M trainable parameters.

\paragraph{Number of hypotheses.}
\label{sec:abl_k}

\begin{figure}[t]
  \centering
  \input{figures/oracle_vs_k}
  \caption{\textbf{Offline loss \vs closed-loop score, against the number of
    hypotheses.} \ours{} with $K\!\in\!\{1,2,3,5\}$.
    (a)~Validation loss of the hypothesis closest to the expert,
    on the temporal trajectory $\mathbf{s}$ (top) and on the path $\mathbf{r}$ (bottom).
    (b)~Bench2Drive driving score (DS) and success rate (SR) averaged on 3 evaluations each.}
  \label{fig:oracle_vs_k}
\end{figure}
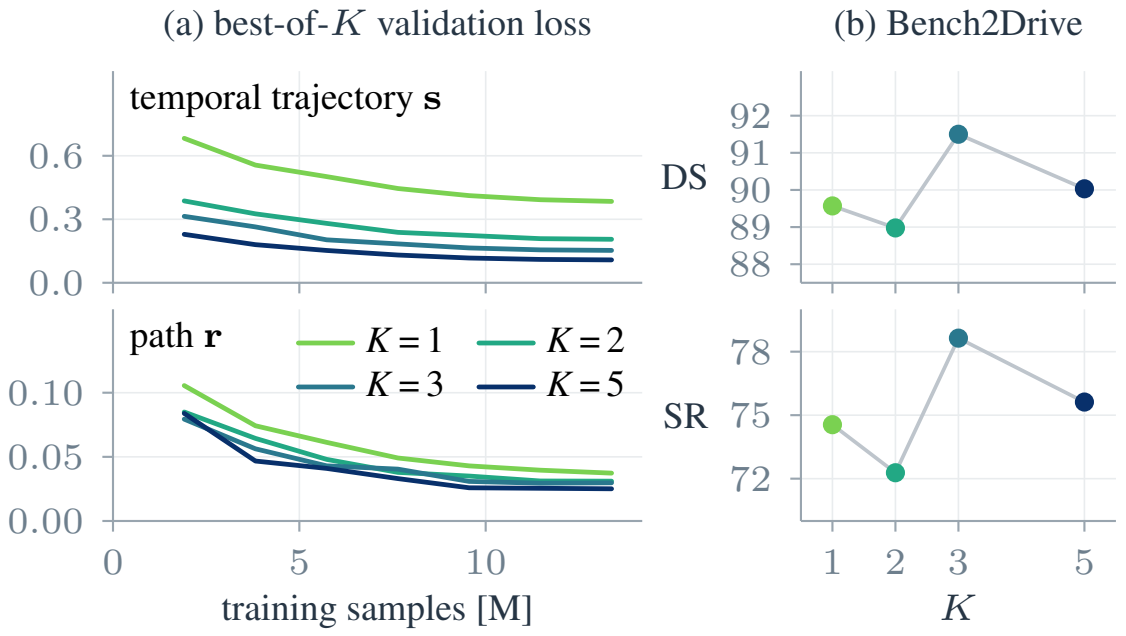

In \autoref{fig:oracle_vs_k}, we compare \ours{} with $K\!\in\!\{1,2,3,5\}$ hypotheses in terms of both their offline validation loss during imitation learning and their closed-loop performance, before post-training.
Offline, the validation loss of the hypothesis closest to the expert keeps decreasing for higher $K$ values: from 0.38 at $K\!=\!1$ to 0.15 at $K\!=\!3$ and 0.11 at $K\!=\!5$ for the temporal trajectory (upper \autoref{fig:oracle_vs_k}a).
These results do not fully correlate with the closed-loop behavior, where $K\!=\!3$ performs best, while further increasing the number of trajectories to $K\!=\!5$ brings no gain (\autoref{fig:oracle_vs_k}b).
More hypotheses do not translate to better closed-loop driving: we observe that additional hypotheses at $K\!=\!5$ mostly refine the speed axis, leading to under-used hypotheses
(see \autoref{sec:supp_spec_runs}).

\subsection{A closer look at the hypotheses}
\label{sec:analysis}
\label{sec:specialisation}
Since each hypothesis in \ours{} is an explicit trajectory, they can be analyzed. Here, we first explore whether they display distinct, interpretable behaviors. We then discuss how they compare to anchors, showing that they act as adaptive anchors that move with each scene.

\begin{figure}[t]
  \centering
  \input{figures/specialisation}
  \caption{\textbf{The hypotheses specialize by speed.}
    Trajectory endpoints for each hypothesis of \ours{}, over \num{2500} steps on
    Bench2Drive. Large markers: per-hypothesis mean over all steps.
    (a)~Raw endpoints. (b)~Endpoints minus the mean of the three hypotheses of
    the same step. $\eta^2$: fraction of the variance explained by hypothesis
    identity; NC acc.: accuracy of a nearest-centroid classifier.
    Each hypothesis covers the output space, from stops to turns (a: NC acc. is close to chance), yet relative to each other they play consistent roles: fast, medium and slow (b: NC acc.\,$=\!0.87$).
    }
  \label{fig:specialisation}
\end{figure}
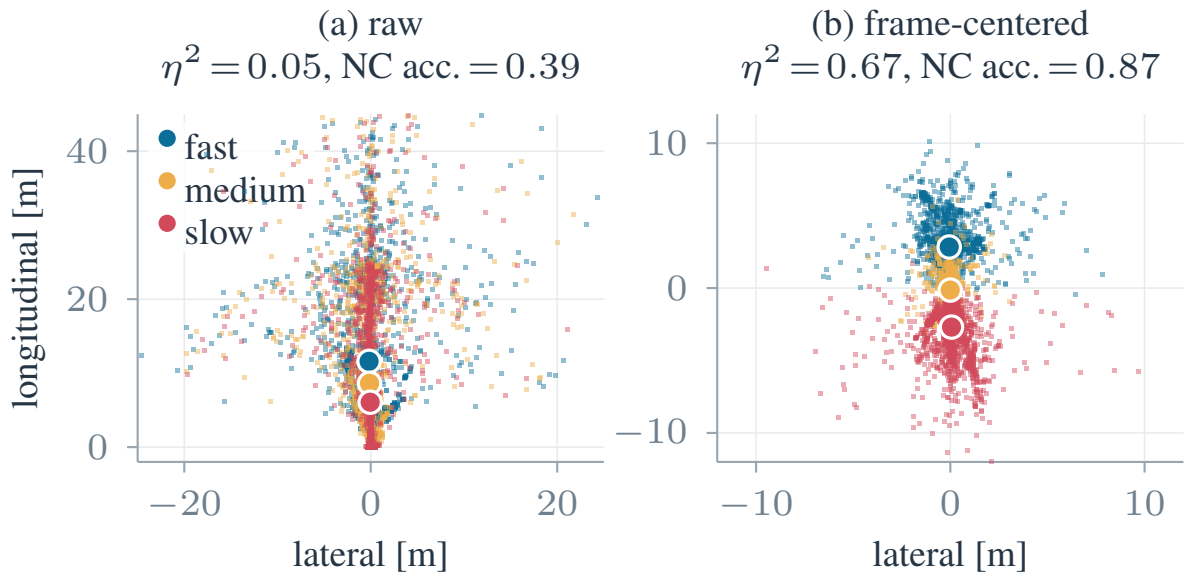

\paragraph{Emergent speed behaviors.}

In \autoref{fig:specialisation}, we show where the three hypotheses end after \SI{2.5}{\second}, averaged over all 220 Bench2Drive routes, both as predicted (\autoref{fig:specialisation}a) and relative to the mean of the $K$ hypotheses at each step (\autoref{fig:specialisation}b). We observe that the raw endpoints of the three hypotheses are nearly indistinguishable: hypothesis identity explains only $\eta^2\!=\!0.05$ of their variance, since the scene (e.g.\ whether the ego car is turning) moves all hypotheses together. Subtracting the per-step mean removes this effect and reveals a clear structure: hypothesis identity now explains $\eta^2\!=\!0.67$ of the variance, and a nearest-centroid classifier is accurate on 87\% of steps. The frame-centered endpoints are ordered along the longitudinal axis, with per-hypothesis mean at \SI{+2.8}{\metre}, \SI{-0.1}{\metre} and \SI{-2.7}{\metre}: one hypothesis is consistently faster, one medium and one slower. The models with $K\!=\!2$ and $K\!=\!5$ split along speed in the same way (\autoref{sec:supp_spec_runs}). Consistently, adding hypotheses lowers the best-of-$K$ loss much more on the temporal trajectory than on the path (\autoref{fig:oracle_vs_k}a, top vs.\ bottom). WTA thus places the hypotheses on speed, where the expert's futures vary most.
This is consistent with observations in~\citep{jaeger2023hidden}.

\paragraph{Driving with one hypothesis.}
Each hypothesis can also drive alone for whole routes, which we further analyze in \autoref{sec:supp_single_head}. We observe that all hypotheses drive well and
the medium is on par with the single-hypothesis model.
This is expected as they represent plausible ways to drive, emerging from the ambiguity of driving. Due to their respective driving styles, they fail differently: the fast one collides more,
while the slow one stalls more until it times out.
Choosing among them helps on both types of failures. Moreover, after post-training on frames where the hypotheses
differ in safety or progress (\autoref{sec:posttrain}), the scorer reaches 92.6\,DS and 80.8\,SR, +6.2\,SR over the single hypothesis.
This closes part of the gap between our learned scorer and a privileged one
(see \autoref{sec:supp_abl_scorer}).

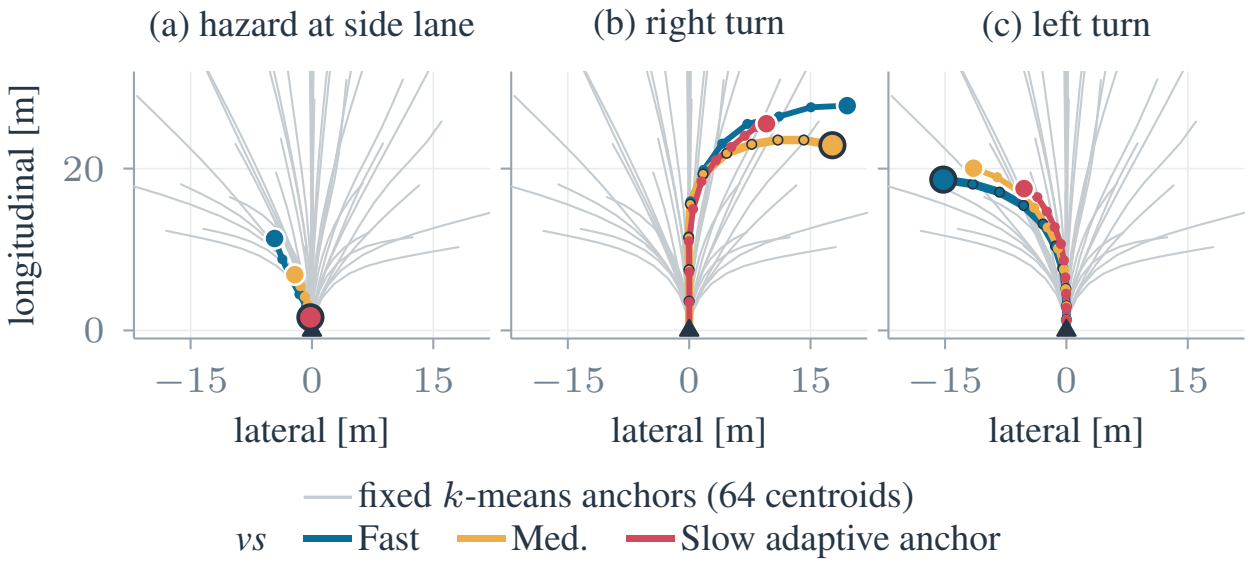
\begin{figure}[t]
  \centering
  \input{figures/kmeans_vs_mcl}
  \caption{\textbf{Fixed vocabulary \vs three learned adaptive anchors.}
    The three hypotheses of \ours{} at three closed-loop steps, over the fixed $k$-means vocabulary of the
    training set (gray). Black outline: executed hypothesis.}
  \label{fig:kmeans_vs_mcl}
\end{figure}

\paragraph{Learned \vs $k$-means anchors.}
\label{sec:anchors_analysis}

In \autoref{fig:kmeans_vs_mcl}, we test if the hypotheses of \ours{} act as fixed anchors, like the trajectory vocabularies of anchor-based planners. Such models typically use the $k$-means centroids of their training set as a fixed vocabulary~\citep{liao2025diffusiondrive,li2024hydramdp}. For comparison, we cluster the \SI{2.5}{\second} temporal trajectories of the 2\,M frames of the SimLingo training set into 64 centroids (gray in \autoref{fig:kmeans_vs_mcl}). This vocabulary is the same in every scene and mirrors how often each behavior occurs in the data (e.g., a single centroid, corresponding to standing still, accounts for 31\% of the training frames). If the hypotheses of \ours{} were close to fixed anchors, each would always fall next to the same centroid. Instead, over the \num{165421} steps driven by \ours{} on Bench2Drive, each hypothesis lands on 63 to 64 centroids and needs 16 to 24 of them to cover 90\% of its trajectories. \autoref{fig:kmeans_vs_mcl} shows why: the hypotheses adapt with the road and scenario, while the vocabulary stays fixed. Anchor-based planners cover this variability with 20 to \num{8192} anchors, most of them irrelevant in a given scene, whereas \ours{} learns three, that adapt to the scene. Their behaviors are diverse as they fall on
three different centroids at 46\% of the steps \vs on the same one at 4.3\%.

\paragraph{Toward explainable-by-design VLAs.}
Chain-of-thought reasoning is often presented as a way to make driving VLAs interpretable~\citep{Xu_2024,sima2024drivelm,tian2024drivevlm}. Yet such rationales do not necessarily reflect the computation that produces the action~\citep{barez2025cot_not_xai}. In \ours{}, by contrast, each hypothesis has a role that can be named (fast, medium or slow) and verified in closed loop, and the trajectory executed is always one of them. \ours{} does not explain \emph{why} a given hypothesis is chosen, but it makes both the futures under consideration and the choice among them observable.

\section{From CARLA to real-world scenes}
\label{sec:alpasim}
All results so far are obtained in CARLA, the simulator from which the training data of \ours{} is collected. We now explore whether \ours{} transfers to new environments. To do so, we evaluate it zero-shot in AlpaSim~\citep{nvidia2025alpasim}, a simulator from which it has seen no data during training and that differs from CARLA: AlpaSim evaluates closed loop driving on photorealistic neural reconstructions of real-world drives.
It consists of \num{1485} nuPlan scenes of navtest~\citep{dauner2024navsim} and the 441 val scenes of NVIDIA's Physical AI (PAI)
dataset~\citep{nvidia2025physicalainurec}.
\input{tables/alpasim}
Without any real-world training data, \ours{} transfers zero-shot to both AlpaSim sets, scoring 83.0 on nuPlan and 57.3 on PAI (\autoref{tab:alpasim}). On nuPlan, it comes close to DiffusionDrive (83.4) that is trained on nuPlan drives. On PAI, it outperforms all reference methods, including Alpamayo~1 and~1.5.
To see whether real-world data can further boost performance, we also fine-tune \ours{} on the training drives of each benchmark, using the logged trajectories as supervision, with default hyperparameters (details in \autoref{sec:supp_alpasim}). After fine-tuning, \ours{} reaches 90.6 on nuPlan and 65.2 on PAI, the best scores in~\autoref{tab:alpasim}. On PAI, with $16\times$~fewer parameters and a single camera, it surpasses Alpamayo~1 and~1.5~\citep{nvidia2025alpamayor1,nvidia2026alpamayo15}, 10.5B-parameter VLAs trained on \num{80}k~hours of real driving from four cameras.

%% file: tables/B2D_scores.tex
\begin{table}[t]
\caption{\textbf{Closed-loop results on Bench2Drive}~\citep{jia2024bench2drive}.
We report success rate \% (SR) and driving score (DS). When stated in the source, we report $\pm$ std, with $^{\S}$ for a mean of 3 training runs, and $^{\P}$ for a mean of 3 evaluations of one model. ``Cam.'' stands for cameras per step,
plus other sensors (L: LiDAR, R: radar).
Results in \textbf{Bold} / \underline{underlined} indicate best / second
best image-only VLA.}

\label{tab:bench2drive}
\centering\footnotesize
\setlength{\tabcolsep}{2.8pt}
\begin{tabular}{lcr@{\hspace{\tabcolsep}}lr@{\hspace{\tabcolsep}}l}
\toprule
Method & Cam. & \multicolumn{2}{c}{DS $\uparrow$} & \multicolumn{2}{c}{SR (\%) $\uparrow$}
\\ \midrule
\rowcolor{gray!10} \multicolumn{6}{l}{\emph{Privileged methods}} \\[2pt]
\rowcolor{gray!10} Think2Drive \citep{li2024think2drive} & --  & 91.85 &  & 85.41 &  \\
\rowcolor{gray!10} LEAD \citep{nguyen2026lead} & --  & 96.80 &  & 96.60 &  \\
\rowcolor{gray!10} PDM-Lite \citep{beisswenger2024pdmlite} & --  & 97.02 &  & 92.27 &  \\
\midrule
\rowcolor{gray!10} \multicolumn{6}{l}{\emph{With LiDAR or radar input}} \\[2pt]
\rowcolor{gray!10} TF++ w/ {\scriptsize VLAAD-MIL} \citep{koran2026vlaadmil} & 1+L  & 86.97 &  & 71.97 &  \\

\rowcolor{gray!10} TFv6 \citep{nguyen2026lead} & 1+L+R  & 95.20 & {\scriptsize\color{black!55}$\pm$0.30} & 86.80 & {\scriptsize\color{black!55}$\pm$0.70}$^{\S}$ \\
\rowcolor{gray!10} BridgeDrive \citep{bridgedrive2026} & 1+L  & 96.34 & {\scriptsize\color{black!55}$\pm$0.55} & 89.25 & {\scriptsize\color{black!55}$\pm$0.50} \\
\midrule
\multicolumn{6}{l}{\emph{Image-only VLAs}} \\[2pt]
ORION \citep{fu2025orion} & 6  & 77.74 &  & 54.62 &  \\
AutoVLA \citep{zhou2025autovla} & 1  & 78.84 &  & 57.73 &  \\
ORION + GeRo \citep{yasarla2026gero} & 6  & 81.90 &  & 60.10 &  \\
SimLingo \citep{renz2025simlingo} & 1 &  85.07 & {\scriptsize\color{black!55}$\pm$0.95} & 67.27 & {\scriptsize\color{black!55}$\pm$2.11}$^{\S}$ \\
TakeVLA \citep{gao2026takevla} & 1  & 89.72 &  & 73.73 &  \\
AnchorVLA \citep{anchorvla2026} & 1  & 89.92 &  & \underline{77.28} &  \\
BLUE \citep{blue2026} & 1 & 90.58 & {\scriptsize\color{black!55}$\pm$0.12} & 76.18 & {\scriptsize\color{black!55}$\pm$0.64} \\
FIVE-VLA \citep{oksuz2026fivevla} & 1  & 90.95 &  & 77.27 & $^{\P}$ \\
LinkVLA \citep{linkvla2026} & 1 & \underline{91.01} &  & 74.55 &  \\

\rowcolor{nicegreen!20!white} \ours{} (ours) & 1 & \textbf{92.59} & {\scriptsize\color{black!55}$\pm$0.49} & \textbf{80.76} & {\scriptsize\color{black!55}$\pm$2.23}$^{\P}$ \\
\bottomrule
\end{tabular}
\end{table}

%% file: tables/F2D_scores.tex
\begin{table}[t]
\caption{\textbf{Closed-loop performance on Fail2Drive}~\citep{fail2drive}. We report success rate \% (SR), driving score (DS) and harmonic mean (HM). We note as $\Delta$ a relative change (\%) from in-distribution to generalization. $^\dagger$ denotes methods that use six cameras unlike other image-only single-view methods.
Results in \textbf{Bold} / \underline{underlined} indicate best / second
best image-only method.}
\label{tab:fail2drive}
\centering\footnotesize\setlength{\tabcolsep}{2pt}
\newcommand{\fdrop}[1]{{\scriptsize\color{black!55}#1}}
\resizebox{\columnwidth}{!}{%
\begin{tabular}{@{}lcccc@{\,}rc@{\,}rc@{\,}r@{}}
\toprule
& \multicolumn{3}{c}{In-distribution} & \multicolumn{6}{c}{Generalization} \\
\cmidrule(lr){2-4}\cmidrule(l){5-10}
Method & DS $\uparrow$ & SR $\uparrow$ & HM $\uparrow$ & DS $\uparrow$ & \multicolumn{1}{c}{\fdrop{$\Delta$}} & SR $\uparrow$ & \multicolumn{1}{c}{\fdrop{$\Delta$}}
& HM $\uparrow$ & \multicolumn{1}{c}{\fdrop{$\Delta$}} \\
\midrule
\rowcolor{gray!10} \multicolumn{10}{l}{\emph{Privileged methods}} \\[2pt]
\rowcolor{gray!10} PlanT~2.0~\citep{gerstenecker2025plant2} & 87.8 & 85.0 & 86.4 & 73.3 & \fdrop{$-$16.5} & 58.0 & \fdrop{$-$31.8} & 64.8 & \fdrop{$-$25.0} \\
\rowcolor{gray!10} PDM-Lite~\citep{fail2drive} & 95.6 & 97.0 & 96.3 & 94.0 & \fdrop{$-$1.7}  & 95.3 & \fdrop{$-$1.8}  & 94.6 & \fdrop{$-$1.7} \\
\midrule
\rowcolor{gray!10} \multicolumn{10}{l}{\emph{With LiDAR input}} \\[2pt]
\rowcolor{gray!10} TF++~\citep{jaeger2023hidden}       & 83.3 & 78.5 & 80.8 & 75.4 & \fdrop{$-$9.5}  & 61.1 & \fdrop{$-$22.2} & 67.5 & \fdrop{$-$16.5} \\
\rowcolor{gray!10} TFv6~\citep{nguyen2026lead}         & 90.2 & 93.3 & 91.7 & 79.5 & \fdrop{$-$11.8} & 70.7 & \fdrop{$-$24.3} & 74.8 & \fdrop{$-$18.4} \\
\rowcolor{gray!10} BridgeDrive~\citep{bridgedrive2026} & 91.6 & 95.0 & 93.3 & 81.9 & \fdrop{$-$10.5} & 75.0 & \fdrop{$-$21.1} & 78.3 & \fdrop{$-$16.0} \\
\midrule
\multicolumn{10}{l}{\emph{Image-only methods}} \\[2pt]
TCP~\citep{wu2022tcp}               & 24.7 & 39.1 & 30.3 & 24.5 & \fdrop{$-$0.8}  & 31.4 & \fdrop{$-$19.7} & 27.5 & \fdrop{$-$9.1} \\
UniAD$^\dagger$~\citep{hu2023uniad}           & 47.5 & 36.3 & 41.2 & 44.0 & \fdrop{$-$7.4}  & 27.6 & \fdrop{$-$24.0} & 33.9 & \fdrop{$-$17.6} \\
Orion$^\dagger$~\citep{fu2025orion}           & 53.0 & 52.0 & 52.5 & 51.2 & \fdrop{$-$3.4}  & 46.0 & \fdrop{$-$11.5} & 48.5 & \fdrop{$-$7.7} \\
HiP-AD$^\dagger$~\citep{tang2025hipad}        & 74.1 & 70.7 & 72.4 & 67.1 & \fdrop{$-$9.4}  & 56.7 & \fdrop{$-$19.8} & 61.5 & \fdrop{$-$15.1} \\
AlignDrive$^\dagger$~\citep{wu2026aligndrive} & 74.7 & 75.7 & 75.2 & 68.6 & \fdrop{$-$8.1}  & \underline{62.7} & \fdrop{$-$17.2} & 65.5 & \fdrop{$-$12.9} \\
SimLingo~\citep{renz2025simlingo}   & 82.6 & 79.3 & 80.9 & 71.7 & \fdrop{$-$13.2} & 55.0 & \fdrop{$-$30.6} & 62.2 & \fdrop{$-$23.1} \\
BLUE~\citep{blue2026}               & 85.7 & \textbf{84.0} & \textbf{84.8} & 73.9 & \fdrop{$-$13.8} & 59.0 & \fdrop{$-$29.8} & 65.6 & \fdrop{$-$22.7} \\
SteerVLA~\citep{gao2026steervla}    & \underline{86.3} & 81.0 & 83.6 & \underline{76.5} & \fdrop{$-$11.3} & 61.3 & \fdrop{$-$24.3} & \underline{68.1} & \fdrop{$-$18.5} \\

\rowcolor{nicegreen!20!white} \ours{} (ours) & \textbf{86.4} & \underline{83.0} & \underline{84.7} & \textbf{78.5} & \fdrop{$-$9.2} & \textbf{67.0} & \fdrop{$-$19.3} & \textbf{72.3} & \fdrop{$-$14.6} \\

\bottomrule
\end{tabular}}
\end{table}

%% file: tables/supp_backbone_variant.tex
\begin{table}[t]
\caption{\textbf{Ablation of the key components} of \ours{} on Bench2Drive: impact of adding the LEAD data to the training set of \ours{} (\vs single-hypothesis model) and of the on-policy post-training of the scorer from \autoref{sec:posttrain} (not applicable to the single-hypothesis model). $\pm$: std over three runs.}
\label{tab:supp_backbone_variant}
\centering\small
\setlength{\tabcolsep}{3.1pt}
\begin{tabular}{lllll}
\toprule
& \multicolumn{2}{c}{Single hypothesis} & \multicolumn{2}{c}{\ours{} ($K\!=\!3$)} \\
\cmidrule(lr){2-3}\cmidrule(l){4-5}
Data & DS $\uparrow$ & SR $\uparrow$ & DS $\uparrow$ & SR $\uparrow$ \\
\midrule
SimLingo & 90.42\,{\scriptsize$\pm$0.38} & 77.88 {\scriptsize$\pm$1.60} & 91.26\,{\scriptsize$\pm$0.28} & 78.64\,{\scriptsize$\pm$1.29} \\
+ LEAD & 89.57\,{\scriptsize$\pm$0.13} & 74.55\,{\scriptsize$\pm$0.79} & 91.50\,{\scriptsize$\pm$0.36} & 78.64\,{\scriptsize$\pm$1.57} \\
\midrule
\rowcolor{nicegreen!20!white}
+ post-train. & -- & -- & \textbf{92.59}\,{\scriptsize$\pm$0.49} & \textbf{80.76}\,{\scriptsize$\pm$2.23} \\
\bottomrule
\end{tabular}
\end{table}

%% file: tables/where.tex
\begin{table}[t]
\caption{\textbf{Placement of the hypotheses.} We report results on Bench2Drive when duplicating different parts of the model. \ding{51} stands for duplicated $K\!=\!3$ times, \ding{55} for shared across hypotheses. The first row is the single-hypothesis model. Train.\ params: number of trainable parameters. s/tick: inference time per simulation step. We report the results of models without post-training.}
\label{tab:where}
\centering\small\setlength{\tabcolsep}{5.8pt}
\begin{tabular}{ccccccc}
\toprule
\multicolumn{3}{c}{Duplicated} & \multicolumn{2}{c}{Driving} & \multicolumn{2}{c}{Cost} \\
\cmidrule(r){1-3}\cmidrule(lr){4-5}\cmidrule(l){6-7}
\begin{tabular}[b]{@{}c@{}}Traj.\\heads\end{tabular}
  & \begin{tabular}[b]{@{}c@{}}Traj.\\queries\end{tabular}
  & \begin{tabular}[b]{@{}c@{}}LLM\\LoRA\end{tabular}
  & DS $\uparrow$ & SR $\uparrow$
  & \begin{tabular}[b]{@{}c@{}}Train.\\params\end{tabular}
  & \begin{tabular}[b]{@{}c@{}}s/tick\\$\downarrow$\end{tabular} \\
\midrule
\ding{55} & \ding{55} & \ding{55} & 89.57 & 74.55 & 148\,M & 1.58 \\
\ding{51} & \ding{55} & \ding{55} & 89.05 & 73.18 & 150\,M & 1.50 \\
\ding{55} & \ding{51} & \ding{55} & 90.98 & 76.82 & 148\,M & 1.57 \\
\rowcolor{nicegreen!20!white} \ding{51} & \ding{51} & \ding{55} & \textbf{91.50} & \textbf{78.64} & 150\,M & 1.64 \\
\ding{55} & \ding{55} & \ding{51} & 87.49 & 70.91 & 184\,M & 3.83 \\
\ding{51} & \ding{51} & \ding{51} & 89.59 & 75.00 & 185\,M & 3.75 \\
\bottomrule
\end{tabular}
\end{table}

%% file: figures/oracle_vs_k.tex
\begin{tikzpicture}
  \definecolor{kOne}{HTML}{7AD151}\definecolor{kTwo}{HTML}{22A884}\definecolor{kThree}{HTML}{2A788E}\definecolor{kFive}{HTML}{08306B}
  \pgfplotsset{
    panel/.style={paper axis, height=1.4cm, ylabel style={rotate=-90, anchor=east, font=\scriptsize}},
    loss axis/.style={panel, width=0.42\linewidth, xmin=0, xmax=14.2, ymin=0, xtick={0,5,10}},
    cl axis/.style={panel, width=0.25\linewidth, xmin=0.5, xmax=5.5, xtick={1,2,3,5}},
    loss curve/.style={line width=0.9pt},
    cl line/.style={palSlate!45, line width=0.7pt, forget plot},
    cl mark/.style={only marks, mark=*, mark size=1.6pt, forget plot},
    K1/.style={kOne}, K2/.style={kTwo}, K3/.style={kThree}, K5/.style={kFive},
  }
  \begin{axis}[loss axis, name=lossS, ymax=1.0, ytick={0,0.3,0.6}, xticklabels={},
      yticklabel style={/pgf/number format/.cd, fixed, fixed zerofill, precision=1},
      title={(a) best-of-$K$ validation loss}]
    \pgfplotsinvokeforeach{1,2,3,5}{
      \addplot[loss curve, K#1] table[x=samples_M, y=speed] {figures/oracle_vs_k/loss_K#1.dat};
    }
    \node[anchor=north west, font=\scriptsize, inner sep=1pt] at (rel axis cs:0.02,0.97) {temporal trajectory $\mathbf{s}$};
  \end{axis}
  \begin{axis}[loss axis, name=lossR, at={(lossS.south west)}, anchor=north west, yshift=-5pt,
      ymax=0.165, ytick={0,0.05,0.1},
      yticklabel style={/pgf/number format/.cd, fixed, fixed zerofill, precision=2},
      xlabel={training samples [M]},
      legend style={at={(rel axis cs:1,1)}, anchor=north east, draw=none, fill=none, font=\scriptsize, inner sep=1pt,
        row sep=-2pt, legend columns=2, /tikz/every even column/.append style={column sep=4pt}},
      legend image post style={xscale=0.6}]
    \pgfplotsinvokeforeach{1,2,3,5}{
      \addplot[loss curve, K#1] table[x=samples_M, y=route] {figures/oracle_vs_k/loss_K#1.dat};
      \addlegendentry{\textit{K}\,=\,#1}
    }
    \node[anchor=north west, font=\scriptsize, inner sep=1pt] at (rel axis cs:0.02,0.97) {path $\mathbf{r}$};
  \end{axis}
  \begin{axis}[cl axis, name=clDS, at={(lossS.north east)}, anchor=north west, xshift=1.05cm,
      ymin=87.5, ymax=93.2, ytick={88,89,90,91,92}, xticklabels={}, ylabel={DS},
      title={(b) Bench2Drive}]
    \addplot[cl line] table[x=K, y=DS] {figures/oracle_vs_k/closed_loop.dat};
    \pgfplotsinvokeforeach{1,2,3,5}{
      \addplot[cl mark, K#1, restrict x to domain=#1:#1] table[x=K, y=DS] {figures/oracle_vs_k/closed_loop.dat};
    }
  \end{axis}
  \begin{axis}[cl axis, name=clSR, at={(clDS.south west)}, anchor=north west, yshift=-5pt,
      ymin=70, ymax=80, ytick={72,75,78}, ylabel={SR}, xlabel={$K$}]
    \addplot[cl line] table[x=K, y=SR] {figures/oracle_vs_k/closed_loop.dat};
    \pgfplotsinvokeforeach{1,2,3,5}{
      \addplot[cl mark, K#1, restrict x to domain=#1:#1] table[x=K, y=SR] {figures/oracle_vs_k/closed_loop.dat};
    }
  \end{axis}
\end{tikzpicture}

%% file: figures/specialisation.tex
\begin{tikzpicture}
  \pgfplotsset{
    spec axis/.style={paper axis, width=0.37\linewidth, height=2.3cm},
    spec dots/.style={only marks, mark=square*, mark size=0.4pt, fill opacity=0.45, draw opacity=0},
    spec mean/.style={only marks, mark=*, mark size=2.1pt, mark options={draw=white, line width=0.6pt}},
  }
  \begin{axis}[spec axis, name=glob, xmin=-25, xmax=25, ymin=-2, ymax=45, xtick={-20,0,20}, ytick={0,20,40},
      xlabel={lateral [m]}, ylabel={longitudinal [m]},
      title={(a) raw\\$\eta^2\!=\!0.05$, NC acc.\,$=\!0.39$}]
    \addplot[spec dots, hyp fast] table[x=lat_fast, y=lon_fast] {figures/specialisation/global.dat};
    \addplot[spec dots, hyp med]  table[x=lat_med,  y=lon_med]  {figures/specialisation/global.dat};
    \addplot[spec dots, hyp slow] table[x=lat_slow, y=lon_slow] {figures/specialisation/global.dat};
    \addplot[spec mean, hyp fast] table[x=lat, y=lon, restrict expr to domain={\coordindex}{0:0}] {figures/specialisation/global_means.dat};
    \addplot[spec mean, hyp med]  table[x=lat, y=lon, restrict expr to domain={\coordindex}{1:1}] {figures/specialisation/global_means.dat};
    \addplot[spec mean, hyp slow] table[x=lat, y=lon, restrict expr to domain={\coordindex}{2:2}] {figures/specialisation/global_means.dat};
    \node[anchor=north west, font=\scriptsize, text=palInk, align=left, inner sep=1.5pt, fill=white, fill opacity=0.85,
        text opacity=1, rounded corners=1pt] at (rel axis cs:0.02,0.98)
      {\textcolor{hypFast}{\large\textbullet}\,fast\\
       \textcolor{hypMed}{\large\textbullet}\,medium\\
       \textcolor{hypSlow}{\large\textbullet}\,slow};
  \end{axis}
  \begin{axis}[spec axis, name=frame, at={(glob.south east)}, anchor=south west, xshift=0.75cm,
      xmin=-12, xmax=12, ymin=-12, ymax=12, xtick={-10,0,10}, ytick={-10,0,10},
      xlabel={lateral [m]},
      title={(b) frame-centered\\$\eta^2\!=\!0.67$, NC acc.\,$=\!0.87$}]
    \addplot[spec dots, hyp fast] table[x=lat_fast, y=lon_fast] {figures/specialisation/frame.dat};
    \addplot[spec dots, hyp med]  table[x=lat_med,  y=lon_med]  {figures/specialisation/frame.dat};
    \addplot[spec dots, hyp slow] table[x=lat_slow, y=lon_slow] {figures/specialisation/frame.dat};
    \addplot[spec mean, hyp fast] table[x=lat, y=lon, restrict expr to domain={\coordindex}{0:0}] {figures/specialisation/frame_means.dat};
    \addplot[spec mean, hyp med]  table[x=lat, y=lon, restrict expr to domain={\coordindex}{1:1}] {figures/specialisation/frame_means.dat};
    \addplot[spec mean, hyp slow] table[x=lat, y=lon, restrict expr to domain={\coordindex}{2:2}] {figures/specialisation/frame_means.dat};
  \end{axis}
\end{tikzpicture}

%% file: figures/kmeans_vs_mcl.tex
\begin{tikzpicture}
  \input{figures/kmeans_vs_mcl/vocab_k64}
  \pgfplotsset{
    km axis/.style={paper axis, width=67pt, height=50.25pt,
      xmin=-22, xmax=22, ymin=-1, ymax=32, xtick={-15,0,15}, ytick={0,20}, xlabel={lateral [m]}},
    km ego/.style={only marks, mark=triangle*, mark size=2pt, palInk},
    km line/.style={hyp #1, line width=1.1pt, km line exec/#1},
    km dots/.style={hyp #1, only marks, mark=*, mark size=0.75pt, restrict expr to domain={\coordindex}{1:9}, km dots exec/#1},
    km end/.style={hyp #1, only marks, mark=*, mark size=1.9pt, mark options={draw=white, line width=0.5pt},
      restrict expr to domain={\coordindex}{10:10}, km end exec/#1},
    km exec/.style={
      km line exec/fast/.style={}, km dots exec/fast/.style={}, km end exec/fast/.style={},
      km line exec/med/.style={},  km dots exec/med/.style={},  km end exec/med/.style={},
      km line exec/slow/.style={}, km dots exec/slow/.style={}, km end exec/slow/.style={},
      km line exec/#1/.style={line width=1.6pt},
      km dots exec/#1/.style={mark size=0.9pt, mark options={draw=palInk, line width=0.3pt}},
      km end exec/#1/.style={mark size=2.3pt, mark options={draw=palInk, line width=0.7pt}}},
  }
  \newcommand{\kmPanel}[5]{%
    \begin{axis}[km axis, name=km#2, #5, title={(#2) #3}, km exec=#4,
        km anchor/.style={palSlate!40, line width=0.4pt}]
      \kmeansVocab
      \pgfplotsinvokeforeach{fast,med,slow}{%
        \addplot[km line=##1] table[x=lat_##1, y=lon_##1] {figures/kmeans_vs_mcl/frame_#1.dat};
        \addplot[km dots=##1] table[x=lat_##1, y=lon_##1] {figures/kmeans_vs_mcl/frame_#1.dat};
      }
      \addplot[km ego] coordinates {(0,0)};
      \pgfplotsinvokeforeach{fast,med,slow}{%
        \addplot[km end=##1] table[x=lat_##1, y=lon_##1] {figures/kmeans_vs_mcl/frame_#1.dat};
      }
    \end{axis}}
  \kmPanel{b}{a}{hazard at side lane}{slow}{ylabel={longitudinal [m]}}
  \kmPanel{e}{b}{right turn}{med}{at={(kma.south east)}, anchor=south west, xshift=4pt, yticklabels={}}
  \kmPanel{f}{c}{left turn}{fast}{at={(kmb.south east)}, anchor=south west, xshift=4pt, yticklabels={}}
  \node[anchor=north, font=\scriptsize, text=palInk, yshift=-1pt, inner sep=1pt] at (current bounding box.south)
    {\begin{tabular}{@{}r@{\quad}l@{}}
       & \textcolor{palSlate!40}{\rule[0.5ex]{1.3em}{0.6pt}}\,fixed $k$-means anchors (64 centroids)\\
     \textit{vs} & \textcolor{hypFast}{\rule[0.45ex]{1.3em}{1.2pt}}\,Fast\quad
     \textcolor{hypMed}{\rule[0.45ex]{1.3em}{1.2pt}}\,Med.\quad
     \textcolor{hypSlow}{\rule[0.45ex]{1.3em}{1.2pt}}\,Slow adaptive anchor
     \end{tabular}};
\end{tikzpicture}

%% file: tables/alpasim.tex
\begin{table}[t]
\caption{\textbf{Closed-loop driving in real-world scenes with AlpaSim}~\citep{nvidia2025alpasim}. nuPlan navtest
(top) and PAI val (bottom). Off., Corr.: scenes (\%) off-road or out of
the corridor. Prog.: route progress (\%). km: kilometers per infraction. Zero-shot: training on CARLA data only. Fine-tuned: on the
training drives of the benchmark.
$^{\dagger}$SimScale checkpoint. \textbf{Bold} / \underline{underlined}: best / second best.}

\label{tab:alpasim}
\centering\footnotesize\setlength{\tabcolsep}{2pt}%
\begin{tabular}{@{}lcccccc@{}}
\toprule
Method & Cam. & Score$\uparrow$ & Off.$\downarrow$ & Corr.$\downarrow$ & Prog.$\uparrow$ & km$\uparrow$ \\
\midrule
\multicolumn{7}{@{}l}{\emph{AlpaSim nuPlan navtest (\num{1485} scenes)}} \\[2pt]
\rowcolor{gray!10} Go straight                       & 0  & 53.1 & 17.0 & 13.2 & 69.6 & 0.11 \\
DiffusionDrive$^{\dagger}$~\citep{liao2025diffusiondrive} & 3  & 83.4 & 7.7 & 4.9 & 81.2 & 0.25 \\
Latent TransFuser$^{\dagger}$~\citep{Chitta_2023}     & 3  & 86.3 & 5.7 & 3.4 & 82.6 & 0.32 \\
GTRS-Dense$^{\dagger}$~\citep{li2025gtrs}             & 3  & \underline{88.5} & \textbf{3.7} & 2.5 & 82.9 & \underline{0.35} \\
\rowcolor{nicegreen!8!white} \ours{} (zero-shot)  & 1  & 83.0 & 6.6 & \underline{2.2} & \underline{84.6} & 0.30 \\
\rowcolor{nicegreen!20!white} \ours{} (fine-tuned) & 1  & \textbf{90.6} & \underline{4.1} & \textbf{0.3} & \textbf{87.7} & \textbf{0.49} \\
\midrule
\multicolumn{7}{@{}l}{\emph{AlpaSim PAI val (441 scenes)}} \\[2pt]
\rowcolor{gray!10} Go straight                       & 0  & 21.7 & 22.7 & 22.9 & 51.1 & 0.27 \\
LTFv6~\citep{nguyen2026lead}                         & 4  & 26.5 & 20.7 & 27.6 & 43.7 & 0.23 \\
LTFv6\,+\,OPTED~\citep{nguyen2026lead,dacol2026opted} & 4  & 41.8 & 11.7 & 18.6 & 73.4 & 0.43 \\
VaVAM\,+\,OPTED~\citep{bartoccioni2025vavam,dacol2026opted}               & 1  & 37.1 & 24.8 & 28.4 & 60.7 & 0.25 \\
Qwen-Drive~1.0~\citep{zhou2026qwendrive}            & 3  & 25.4 & 18.3 & 19.0 & 39.1 & 0.21 \\
Alpamayo~1~\citep{nvidia2025alpamayor1}             & 4  & 56.0 & 10.3 & 24.3 & 75.3 & \textbf{0.96} \\
Alpamayo~1.5~\citep{nvidia2026alpamayo15}            & 4  & 55.3 & 11.3 & 25.4 & \underline{76.3} & \underline{0.94} \\
\rowcolor{nicegreen!8!white} \ours{} (zero-shot)  & 1  & \underline{57.3} & \textbf{5.7} & \underline{4.3} & 59.8 & 0.75 \\
\rowcolor{nicegreen!20!white} \ours{} (fine-tuned) & 1  & \textbf{65.2} & \underline{5.9} & \textbf{4.1} & \textbf{80.3} & 0.76 \\
\bottomrule
\end{tabular}
\end{table}

%% file: sec/5_conclusion.tex
\section{Conclusion}
\label{sec:conclusion}

In this work, we propose a multi-hypothesis VLA through multiple choice learning.
Our framework is simple: $K$ hypothesis queries and heads, trained with a winner-takes-all loss, selected by a scorer integrated into the language backbone, learn to generate scene-conditioned anchors in a single forward pass.
The hypotheses specialize into distinct speed roles, making both the alternatives considered and the executed plan directly inspectable.
Trained in CARLA only, \ours{} also shows strong capabilities in real-world driving in
AlpaSim zero-shot, and fine-tuning on real drives improves it further.

\pagebreak
\paragraph{Limitations.}
We evaluate \ours{}  in closed loop in CARLA and in AlpaSim's photorealistic reconstructions, but not on a real vehicle, therefore its real-world behavior remains to be measured. Moreover, \ours{}, similarly to other VLAs, relies only on a single front camera at the current step, without past frames, additional cameras or LiDAR.
How \ours{} can best exploit temporal context and additional sensors remains an interesting direction for future work.

%% file: sec/X_suppl.tex
\clearpage
\hypersetup{pageanchor=false}
\setcounter{page}{1}
\maketitlesupplementary
\appendix

\etocdepthtag.toc{appendix}
\etocsettagdepth{main}{none}
\etocsettagdepth{appendix}{subsection}
\etocsettocstyle{\noindent\textbf{Contents}\par\smallskip}{\medskip}
\tableofcontents

\section{Implementation details}
\label{sec:supp_impl}

\subsection{Model details}
\label{sec:supp_model}

We summarize the model details in \autoref{tab:model_details} and describe the language tasks inherited from SimLingo~\citep{renz2025simlingo} in \autoref{tab:supp_training_tasks}.

\begin{table}[t]
  \centering
  \caption{\textbf{Model details.}}
  \label{tab:model_details}
  \begin{tabular}{@{}ll@{}}
    \toprule
    Component & Value \\
    \midrule
    \multicolumn{2}{@{}l}{\textit{Backbone}} \\
    MLLM                               & FastVLM-0.5B~\citep{Vasu_2025} \\
    Image encoder                      & FastViTHD \\
    LLM                                & Qwen2-0.5B \\
    Vision–language projector          & 2-layer MLP \\
    Input image size                   & $448\!\times\!896$ \\
    Visual tokens                      & 98 \\
    Prompt tokens (incl.\ CoT)         & 150 \\
    \midrule
    \multicolumn{2}{@{}l}{\textit{Trajectory queries}} \\
    Queries per hypothesis $S$         & 30 (20 path, 10 trajectory) \\
    Number of hypotheses $K$           & 3 \\
    Total query tokens $K\!\times\!S$  & 90 \\
    \midrule
    \multicolumn{2}{@{}l}{\textit{Driving outputs}} \\
    Decoders                           & 2 MLPs (path, trajectory) \\
    Path $\mathbf{r}$ (2D waypoints)        & $20\!\times\!2$, \SI{1}{\metre} step \\
    Trajectory $\mathbf{s}$ (2D waypoints)  & $10\!\times\!2$, \SI{0.25}{\second} step \\
    \midrule
    \multicolumn{2}{@{}l}{\textit{Losses and scorer}} \\
    Smooth-$\ell_1$ threshold $\beta$  & \SI{1}{\metre} \\
    $\ell_\textit{lang}$               & Cross-entropy\\
    Scorer head                        & One 2-layer MLP per block \\
    Scoring queries $n$                & 15 \\
    Scoring loss                  & Cross-entropy \\
    \bottomrule
  \end{tabular}
\end{table}

\input{tables/supp_training_tasks}

\subsection{Training and evaluation details}
\label{sec:supp_eval_protocol}
We list all training and evaluation details in \autoref{tab:hyperparams}.

\begin{table}[t]
  \centering
  \caption{\textbf{Training and evaluation hyperparameters.}}
  \label{tab:hyperparams}
  \small
  \begin{tabular}{@{}ll@{}}
    \toprule
    Hyperparameter & Value \\
    \midrule
    \multicolumn{2}{@{}l}{\textit{Training}} \\
    LoRA rank / $\alpha$           & 32 / 64 \\
    $\lambda$                          & 1 \\
    Epochs                             & 14 \\
    Samples per epoch                  & \num{955584} \\
    Global batch size                  & 96 \\
    Optimizer                     & AdamW \\
    Peak learning rate            & \num{3e-5} \\
    Schedule                      & one-cycle, 5\% warm-up \\
    Precision                          & fp16 (mixed) \\
    Hardware                           & 8$\times$ NVIDIA H100 \\
    \midrule
    \multicolumn{2}{@{}l}{\textit{Closed-loop evaluation}} \\
    Precision                          & fp16 (pure) \\
    Attention                          & eager \\
    Hardware                           & NVIDIA V100 \\
    \bottomrule
  \end{tabular}
\end{table}

\subsection{On-policy post-training}
\label{sec:supp_posttrain_impl}

In this section, we give more details on our on-policy post-training framework, complementing \autoref{sec:posttrain}.

\subsubsection{Introducing privileged experts}
\label{sec:supp_priv_experts}
We introduce two privileged experts to label the on-policy data. Both are run at
every closed-loop step of CARLA from the simulator state, without driving the vehicle.
The first, which we name the \emph{PDM score expert}, produces PDM scores as in NAVSIM~\citep{dauner2024navsim}: it forecasts
the surrounding agents at constant velocity and scores each hypothesis against this forecast. The second, which we name
the \emph{LEAD expert scorer}, applies the decision rule of the LEAD expert~\citep{nguyen2026lead}
to each hypothesis: it checks the hypothesis
for collisions with the forecast vehicles and computes the speed that LEAD would drive at.

\subsubsection{Data collection and labeling}
\label{sec:supp_onpolicy_collection}

\paragraph{On-policy data collection.}
We run \ours{}, before post-training,
on 400 CARLA routes of the SimLingo training
set \citep{renz2025simlingo}, covering all scenario types and disjoint from the
Bench2Drive routes~\citep{jia2024bench2drive}, with $5$ traffic seeds each.
This yields \num{1994} completed recordings and a total of \SI{29}{\hour} of driving.
We hold out 80 of the 400 routes for validation.

At each timestep, a privileged labeling mechanism evaluates the $K$ hypotheses with the two experts of
\autoref{sec:supp_priv_experts} and assigns each a cost (\autoref{eq:cost_labeling}).
Specifically, our labeling considers the following aspects:
\begin{itemize}
    \item \textbf{At-fault collisions.} The PDM score expert simulates the $k$-th hypothesis against
          the forecast motion of the surrounding agents and checks whether it leads to a collision
          for which the ego vehicle is at fault (its no-at-fault-collision term $\mathrm{noc}^{\textit{PDM}}_k$ is 1 if hypothesis $k$ is deemed safe on this criterion, 0 otherwise).
    \item \textbf{Collisions with forecast vehicles.}
          In the LEAD expert scorer, the ego vehicle's bounding box, moved along the $k$-th hypothesis and enlarged as a
          safety margin when the ego drives faster than \SI{5}{\metre\per\second}, is tested for collisions frame by
          frame at 20\,Hz against the forecast boxes of the surrounding vehicles. The leading vehicle, which LEAD follows with
          the Intelligent Driver Model (IDM), and trailing vehicles are excluded.
          The collision-free term $\mathrm{cf}^{\textit{LEAD}}_k$ is 1 if no collision is found, 0 otherwise.
    \item \textbf{Speed.} The LEAD expert scorer's target speed $v^\star_k$ is the lowest of several caps: the speed
          limit, a car-following cap behind the leading vehicle and any cyclist or
          pedestrian on the $k$-th hypothesis's path, and a stop at red lights and stop signs.%
\end{itemize}

These aspects are combined into a single cost per hypothesis. A hypothesis is deemed
\emph{safe} if it passes both collision checks,
\begin{equation}
    s_k = \mathrm{noc}^{\textit{PDM}}_k \cdot \mathrm{cf}^{\textit{LEAD}}_k,
\end{equation}
and its cost sums a penalty of 5 if it is unsafe and the absolute difference (in m/s) between its speed $v_k$, measured 0.5\,s ahead, and the LEAD expert scorer's target speed $v^\star_k$:
\begin{equation}
\label{eq:cost_labeling}
    C_k = 5 \, (1 - s_k) + \left| v_k - v^\star_k \right| .
\end{equation}
The penalty dominates the speed term in practice, so a safe hypothesis is preferred
over an unsafe one. Among hypotheses with the same safety status, the one closest to the target speed $v^\star_k$ is preferred.

\input{tables/posttrain_data}
\paragraph{Data buckets.}
We sort the collected data into three disjoint buckets.
\emph{Collision windows} are frames 1 to \SI{4}{\second} before one of the 576 collisions of the
collection, kept only if at least one hypothesis is safe.
\emph{Stalls} are frames where the ego has been stopped for at least \SI{2}{\second} while the
expert speed is at least \SI{2}{\metre\per\second}, with no hazard ahead and at
least one safe hypothesis.
Frames within 2\,s after a collision are discarded.
All remaining frames are \emph{Ordinary}.
The training split counts \num{3299} collision-window, \num{58254} stall and \num{250355}
ordinary frames (\autoref{tab:posttrain_data}).

\subsubsection{Scorer post-training}
\label{sec:supp_posttrain_scorer}

\paragraph{Supervision.}
Only the collision-window and stall frames are supervised with the costs $C_k$ (\autoref{eq:cost_labeling}),
which we turn into a soft target $q_k\!=\!\mathrm{softmax}_k\!\big(-(C_k-\min_j C_j)/T\big)$ with \mbox{$T\!=\!1$}.
On ordinary frames, we instead distill the scorer logits $\mathbf{z}^0$ recorded at collection time, before post-training.
This keeps the scorer's choices close to those of the collection policy wherever no failure was observed.
With $p\!=\!\mathrm{softmax}(\mathbf{z})$ the scorer's distribution during post-training, the per-frame loss is
\begin{equation}
  \ell\!=\!
  \left\{\begin{array}{@{}l@{\;}l@{}}
    -\textstyle\sum_k q_k \log p_k & \text{collision/stall frame},\\
    \mathrm{KL}\big(\mathrm{softmax}(\mathbf{z}^0)\,\|\,p\big) & \text{ordinary frame,}\\
    \mathrm{CE}\big(\mathbf{z}, \arg\min_k \mathcal{L}_k\big) & \text{off-policy frame (\autoref{eq:total}).}
  \end{array}\right.
  \label{eq:posttrain_loss}
\end{equation}

\paragraph{Post-training setup.}
We initialize post-training from the final checkpoint of the initial training (\autoref{eq:total})
and update only the $n$ scoring queries and the $K$ scorer heads (\num{703107} parameters,
0.11\% of the model). We freeze the rest of the model and run it in evaluation mode.
The hypotheses have already converged: over the last epoch, their best-of-$K$ validation loss changes
by 1\% on the temporal trajectory $\mathbf{s}$ and not at all on the path $\mathbf{r}$ (\autoref{fig:oracle_vs_k}a).
Since no hypothesis attends to the scoring queries (\autoref{sec:scorer}), the $K$ hypotheses are
unchanged, and only the choice of the driven hypothesis differs from the initial model. For the same
reason, the objective reduces to the scoring terms of \autoref{eq:posttrain_loss}.
We compose each per-GPU batch of 12 frames from 3 on-policy frames and 9 off-policy frames, drawn
with the initial training's sampler. We include the off-policy frames to keep the scorer calibrated
on the expert's state distribution.
We define an epoch as one pass over the on-policy training pool, with collision-window frames
repeated 8 times, plus three times as many off-policy draws. This gives \num{13958} optimizer steps
per epoch at an effective batch of 96 frames.
We summarize all the hyperparameters in \autoref{tab:posttrain_details}.

\begin{table}[t]
  \centering
  \caption{\textbf{Scorer post-training details.}}
  \label{tab:posttrain_details}
  \small
  \begin{tabular}{@{}ll@{}}
    \toprule
    Setting & Value \\
    \midrule
    \multicolumn{2}{@{}l}{\textit{Model}} \\
    Trainable parameters               & \num{703107} (0.11\%) \\
    Objective                          & scoring terms of \autoref{eq:posttrain_loss} \\
    \midrule
    \multicolumn{2}{@{}l}{\textit{Data}} \\
    Per-GPU batch                      & 12 \scriptsize{(3 on-policy, 9 off-policy)} \\
    Gradient accumulation              & 2 steps \\
    Effective batch size               & 96 \\
    Collision-window repetition        & $8\times$ \\
    Steps per epoch                    & \num{13958} \\
    \midrule
    \multicolumn{2}{@{}l}{\textit{Optimization}} \\
    Optimizer                          & AdamW \\
    Peak learning rate                 & $2\!\times\!10^{-5}$ \\
    Schedule                           & one-cycle, 5\% warm-up \\
    Precision                          & fp16 (mixed) \\
    Epochs                             & 3 \\
    Hardware                           & 4$\times$ NVIDIA H100 (\SI{7.6}{\hour}) \\
    \bottomrule
  \end{tabular}
\end{table}

\subsection{AlpaSim implementation for real-world scenes}
\label{sec:supp_alpasim}
In this section, we give complementary details for the AlpaSim evaluation and fine-tuning discussed in \autoref{sec:alpasim}.

\paragraph{Settings.}
\ours{} is evaluated on the whole val split of each benchmark: the
\num{1485} nuPlan scenes of navtest~\citep{dauner2024navsim}, along the benchmark's own route, and the
441 scenes of Physical AI (PAI) val~\citep{nvidia2025physicalainurec}. At every step, AlpaSim renders the cameras of the
recording vehicle. The camera of \ours{} ($1024\!\times\!512$ pixels, \ang{110}
field of view, facing forward, as in CARLA) is synthesized from three of these
renders, the front wide and the two cross cameras on PAI, and CAM\_F0, CAM\_L0
and CAM\_R0 on nuPlan, by a rotation of each pixel's ray. It holds no
information beyond these rendered images.
The model is prompted to drive without
chain of thought,
with its speed and two target points 20 and \SI{60}{\meter}
ahead.
As in CARLA, its temporal trajectory $\hat{\mathbf{s}}$ gives the timing of the
plan and its path $\hat{\mathbf{r}}$ gives the geometry.
The controller is AlpaSim's linear MPC, which tracks this plan. The model runs in evaluation mode, in fp16.

\input{tables/supp_b2d_full}
\paragraph{Fine-tuning.}
The fine-tuned model starts from the CARLA checkpoint of \ours{}, post-trained as in \autoref{sec:posttrain} (the model of \autoref{tab:bench2drive}), and trains for 5 epochs at a learning rate of $10^{-5}$
on the training drives of each benchmark separately: \num{86354} frames of navtrain for
nuPlan and \num{116068} frames of PAI train for PAI, labeled with the logged
drive. Its camera is synthesized as at evaluation: from AlpaSim's renders
along the recorded drive on PAI, and from the real camera images of navtrain on
nuPlan. It uses driving supervision only, without shift augmentation. The last
epoch is evaluated: no checkpoint is chosen on val.

\section{Additional driving results}
\label{sec:supp_driving}
\subsection{Additional results on Bench2Drive}
\label{sec:supp_b2d_cot}
\paragraph{Full evaluation results.}
\label{sec:supp_b2d_full}
\autoref{tab:supp_b2d_full} completes \autoref{tab:bench2drive} with the two other metrics of
Bench2Drive~\citep{jia2024bench2drive} (efficiency and comfortness) for \ours{} before and after the on-policy post-training of
\autoref{sec:posttrain}, and for the methods of \autoref{tab:bench2drive} that also report them.
Efficiency is the speed of the ego vehicle as a percentage of the speed of the surrounding traffic,
averaged over several checkpoints along each route, with values above 1000\% excluded.
Comfortness is the fraction of trajectory segments within the jerk and acceleration thresholds.
\ours{} drives at the pace of the strongest image-only VLAs (an efficiency of 252, against 249 to 256 for TakeVLA,
AnchorVLA, FIVE-VLA and LinkVLA), and post-training changes neither metric by more than the variation between
evaluations.

\paragraph{Driving with a single hypothesis.}
\label{sec:supp_single_head}

Individual hypotheses can also be executed on their own.
In \autoref{tab:single_head} we compare the results when each hypothesis of \ours{} is fixed for whole
routes. The medium-paced hypothesis
drives on its own, with scores comparable to or better than a single-hypothesis model (driving score of 90.58, \autoref{tab:single_head}, \vs 89.57 for the single-hypothesis model, \autoref{fig:oracle_vs_k}). The slow hypothesis tends not to finish its routes: driven all along, the ego can stall until the route or scenario times out (42 timeouts, about 5 and 10 times more than with the medium and fast hypotheses, respectively).
On the other hand, the fast hypothesis shows the highest risk: driven alone, it is the fastest (mean ego speed of
\SI{3.27}{\metre\per\second}, against 2.24 and \SI{1.02}{\metre\per\second} for the medium and slow ones) and collides with
vehicles 59 times, against 32 times for each of the other two.
Each hypothesis thus better suits some situations and fails in others: the scorer choosing among them remains a key component of this complementarity.

\input{tables/single_head}

\paragraph{Impact of post-training.}
\label{sec:supp_posttrain_scenarios}
\input{tables/supp_posttrain_scenarios}
\autoref{tab:supp_posttrain_scenarios} breaks down the effect of the on-policy post-training of
\autoref{sec:posttrain} by Bench2Drive scenario type (44 types of 5 routes). It compares the three evaluations of the
model before post-training with the three evaluations after it, whose means are reported in \autoref{tab:supp_b2d_full}.
With five routes per scenario, one collision moves the driving score of a scenario by about 8 points, and the score of
63 of the 220 routes already changes between the three evaluations of the initial model. A scenario therefore counts as
improved or harmed only when its mean driving score changes by at least 4 points, i.e., half a collision.

The nine improved scenarios avoid about half of their vehicle collisions (7.7 \vs 14.3 on average), as well as their
layout collisions and blocked routes. The four harmed scenarios lose to additional vehicle collisions (7.7 \vs 3.7), not
to timeouts. The other 31 scenarios change little, and 12 of them score at least 99 in all six evaluations, which leaves
nothing to gain. Post-training only changes which hypothesis is executed: it cannot avoid an infraction that all three
hypotheses would lead to.

\input{tables/supp_posttrain_infractions}
\input{tables/supp_f2d_categories}
Over the whole benchmark, \autoref{tab:supp_posttrain_infractions} compares the infractions before and after
post-training, each averaged over three evaluations. The largest change is in vehicle collisions (30.3 \vs 34.0), while every other type changes by less than two infractions. On average, 216.7 of the 220
routes are completed instead of 214.3. The pace increases slightly (mean ego speed of \SI{2.82}{\metre\per\second}
\vs \SI{2.71}{\metre\per\second}), as the scorer executes the fast hypothesis more often after post-training: in 18\% of the steps \vs
17\%. This shift appears in the improved and harmed scenarios alike, so it does not by itself explain which
scenarios gain or lose.

\paragraph{Learned \vs $k$-means anchors.}
\label{sec:supp_anchors}
\autoref{fig:kmeans_vs_mcl} complements the comparison of \autoref{sec:anchors_analysis}. The vocabulary is
the $k$-means clustering ($k\!=\!64$) of the \SI{2.5}{\second} temporal trajectories $\mathbf{s}$ of the \num{2040013}
frames of the SimLingo training set. Each centroid is drawn in gray, darker when its
cluster holds more frames. The three panels are closed-loop steps of the post-trained \ours{} on Bench2Drive: a
hazard at the side of the lane (a), a right turn (b) and a left turn (c). Each hypothesis is drawn in the ego frame up to its endpoint,
\SI{2.5}{\second} ahead.
We observe that in all three steps the hypotheses follow the geometry of the scene, while the vocabulary stays the same.

\subsection{Additional results on Fail2Drive}
\label{sec:supp_f2d_results}

\label{sec:supp_f2d_categories}
\autoref{tab:supp_f2d_categories} breaks down the results of \autoref{tab:fail2drive} by the four scenario
categories of Fail2Drive~\citep{fail2drive}, in the format of its own per-category table: the harmonic mean (HM) of the
generalization routes of each category, and its relative change from the in-distribution routes of the same category.
\ours{} has the highest score of all image-only methods in every category, before and after post-training.
As for every other method, Behavior is the category with the largest drop (41--45\%, against 31--68\% for the
baselines).
Post-training raises the Visual-lon, Behavior and Robustness scores and lowers the Visual-lat one.

\section{Additional ablation results}
\label{sec:supp_ablations}

\subsection{Scoring policies}
\label{sec:supp_abl_scorer}
\input{tables/oracle}
In this section, we study the effectiveness of our scorer. To isolate scoring quality, we compare our learned scorer with privileged-information scorers that choose among the same hypotheses, those proposed by \ours{}. To build these privileged scorers, we leverage and adapt the two experts of \autoref{sec:supp_priv_experts}, and compare them with the learned scorer of \ours{}, before and after the post-training
of \autoref{sec:posttrain}.
The LEAD expert scorer applies the LEAD expert, at every step, to the hypotheses proposed by \ours{}, with
privileged simulator information beyond the front camera: it discards the hypotheses that leave the route or collide with
the forecast vehicles, and executes, among the remaining hypotheses, the one whose speed best matches its target speed (the slowest one if none
remains).
We also use the PDM score expert introduced in \autoref{sec:supp_priv_experts}, not as a scorer on its own, but as a filter on the
post-trained learned scorer (PDM score expert filter). Specifically, at every step, the PDM score expert filter forecasts the surrounding agents at constant
velocity and discards the hypotheses that lead to an at-fault collision over their \SI{2.5}{\second} horizon, leave the
drivable area, enter a red-light stop area or drive against the lane direction. The learned scorer then executes its
preferred hypothesis among the remaining ones, or among all of them if none remains.

We report in \autoref{tab:oracle} the driving score, success rate and switch rate (the share of consecutive steps at which the executed hypothesis changes over all steps of all routes) on Bench2Drive.
The two privileged scorers reach similar results: 93.23 and 92.56 DS, 81.82 and 81.36 SR for the LEAD expert scorer
and the PDM score expert filter respectively.
Without access to privileged information at inference, post-training closes about two thirds of the gap between the
learned scorer and the LEAD expert scorer: 63\% of it in DS (92.59 after post-training \vs 91.50 before, against 93.23)
and 67\% in SR (80.76 \vs 78.64, against 81.82). It also brings the learned scorer to the DS of the PDM score expert
filter (92.59 \vs 92.56), and closes 78\% of the gap to its SR (81.36).

\subsection{MLLM backbone}
\label{sec:supp_mcl_internvl}
\autoref{tab:supp_backbone_internvl} reports \ours{} after the on-policy post-training of \autoref{sec:posttrain} with two
backbones: FastVLM and InternVL2-1B, the backbone used by
SimLingo~\cite{renz2025simlingo}. To fully isolate the impact of the backbone, we report both models trained on the same data with the same recipe,
and post-trained with the same framework, each on its own on-policy collection over the same routes. FastVLM gives the best scores, with 3.4 more points in DS and 6.2 in SR.
\input{tables/supp_backbone_internvl}

\subsection{Masking between hypothesis blocks}
\label{sec:supp_masking}
In \ours{}, the $K$ hypothesis blocks follow one another under the causal attention of the LLM
(\autoref{sec:mcl}): block $k$ attends to the prompt and to the blocks before it. The
hypotheses are therefore not symmetric. We compare this approach (which we call ``causal'') with a masked variant in which the blocks are independent. Each block attends only to the prompt and to its own queries, and all blocks share the same position ids,
so that they differ only by their learned query embeddings. The scoring queries still attend to all $K$ blocks: for
them, the blocks are encoded at consecutive positions, as in the causal variant.
Both models are trained on the same data with the same recipe, and \autoref{tab:supp_masking}
compares them without post-training.

Masking lowers the driving score by 1.7 points (89.76 \vs 91.50 DS) and success rate by 4.5 points (74.09 \vs 78.64 SR), with a similar number of
collisions (38 \vs 37.3).
In its single evaluation, the masked model scores below each of the three evaluations of the causal approach (91.08 to 91.73 DS, 76.82 to 79.55 SR). Letting each hypothesis block attend to the previous ones, with asymmetric information access, is thus beneficial for closed-loop driving. As a result, \ours{} keeps the plain causal attention, which requires no change to the forward pass of the LLM.

\input{tables/supp_masking}

\subsection{Scoring queries}
\label{sec:supp_scoring_queries}
The scorer of \autoref{sec:scorer} reads the outputs of $n$ learned scoring queries, appended after the $K$
hypothesis blocks.
In this section, we vary the number of scoring queries in \autoref{tab:supp_scorer_queries}, and compare per-block scoring
queries with trailing ones in \autoref{tab:supp_scorer_per_block}.

\paragraph{Number of scoring queries.}
\autoref{tab:supp_scorer_queries} reports the driving scores on Bench2Drive when varying the number $n$ of scoring queries of \ours{}, appended after the hypothesis blocks.
Driving score and success rate increase from $n\!=\!3$ (88.36\,DS, 72.73\,SR) to $n\!=\!15$ (91.50\,DS, 78.64\,SR).
\ours{} uses $n\!=\!15$.

\input{tables/supp_scorer_queries}
\paragraph{Position of the scoring queries.}
\input{tables/supp_scorer_per_block}
In the scorer of \ours{} (\autoref{sec:scorer}), the $n$ scoring queries are trailing queries as they follow the last hypothesis block. As a result, each of them
attends to the prompt and to all $K$ hypotheses, and their outputs are averaged into one vector shared by the $K$ MLP scoring heads as input.
We introduce here a per-block variant that, instead, gives each hypothesis block its own group of $n/K$ scoring queries, placed right after the
30 path and trajectory queries of that block, with learned embeddings specific to the block.
The outputs of group $k$ are averaged into a vector of its own, from which the $k$-th MLP scoring head produces $z_k$.
With $6$ queries per block and $K\!=\!3$, the variant uses 18 scoring queries in total, so it is compared with
$n\!=\!18$ trailing queries. The two models are otherwise identical.
Under causal attention, group $k$ sees the prompt and hypotheses 1 to $k$ only: the first group scores its hypothesis
without seeing the other two, and only the last group sees all of them.
\autoref{tab:supp_scorer_per_block} shows that the per-block queries lose 1.2\,DS and 3.6\,SR against the trailing
queries, with the same number of collisions. Consequently, we adopt trailing queries, which attend to every hypothesis, for the scoring design of \ours{}.

\subsection{On-policy post-training ablation}
\label{sec:supp_posttrain_ablation}
We analyze which modules to post-train. Specifically, we compare in~\autoref{tab:supp_posttrain_modules} the impact of post-training the full model, only the scorer heads, and the scorer heads together with the scoring queries, while freezing the rest.
Post-training only the scorer heads together with the scoring queries (\SI{0.70}{M}
trainable parameters) gives the best results, raising DS from 91.50 to 92.59 and SR from 78.64 to
80.76 over the initial model. Post-training the full model
(\SI{150}{M} parameters) leaves performance unchanged (91.63 DS, 78.60 SR), while post-training the
scorer heads alone degrades it (90.48 DS, 77.70 SR).
The gain thus requires training the scoring queries, which are as much a part of the scorer as its scoring heads.
The heads only read the final hidden states of these queries, whereas the queries attend through every LLM layer to the
prompt, the image and the $K$ hypothesis blocks: training them adapts the scoring representation computed by the MLLM
backbone itself.
Together, the scoring heads and queries represent only 0.11\% of the \SI{644}{M} parameters of the model.

\input{tables/supp_posttrain_modules}

\section{Additional analysis results}
\label{sec:supp_analysis}

\subsection{Number of hypotheses}
\label{sec:supp_spec_runs}
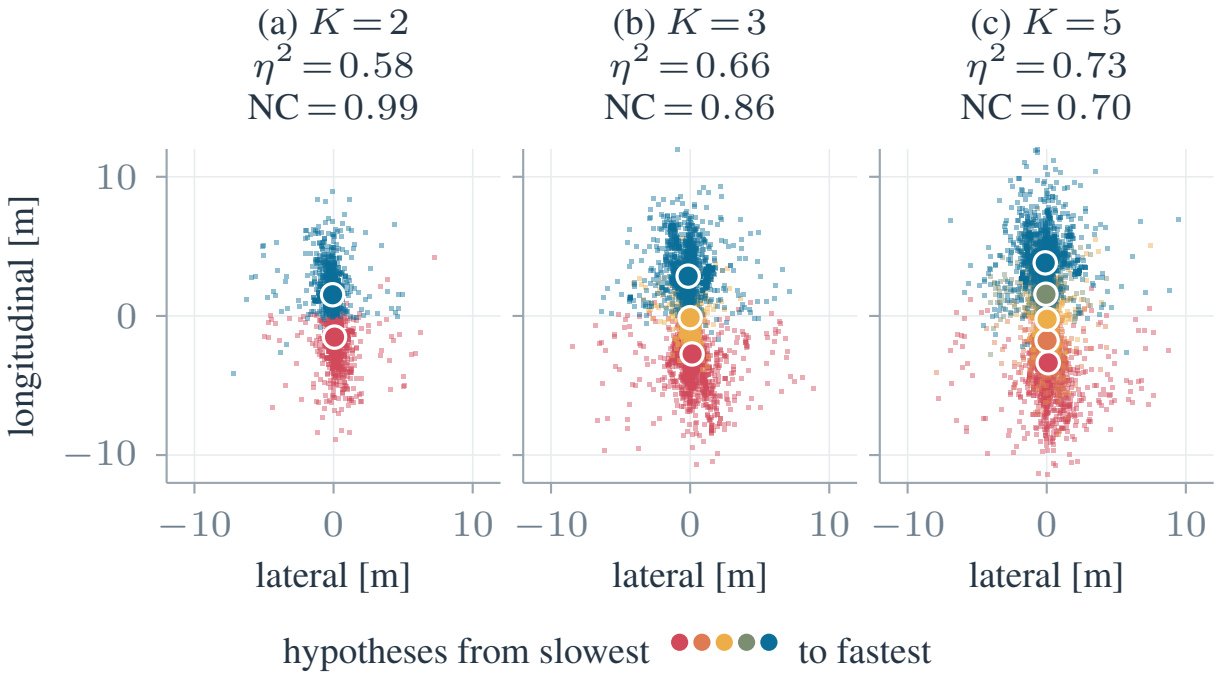
\begin{figure}[!h]
  \centering
  \input{figures/specialisation_k2_k5}
  \caption{\textbf{Hypothesis specialization in closed loop, for different numbers of hypotheses $K$.} Frame-centered
    \SI{2.5}{\second} endpoints, as in \autoref{fig:specialisation}b, for the models with $K\!=\!2$ (a), $K\!=\!3$ (b)
    and $K\!=\!5$ (c) (training recipe of \autoref{tab:bench2drive}, without post-training). One evaluation each over the 220 Bench2Drive routes (\num{20000} steps sampled, \num{2500} drawn). Large
    markers: per-hypothesis mean. NC: accuracy of the nearest-centroid classifier.}
  \label{fig:supp_specialisation_K5}
\end{figure}

\autoref{fig:supp_specialisation_K5} extends \autoref{fig:specialisation}b of the main paper for $K\!=\!2$, 3 and 5. All three models
split the same way: after subtracting the per-step mean, the hypotheses are ordered along the longitudinal axis, with
lateral offsets within \SI{0.11}{\metre}.
We observe that the two fastest hypotheses are little used for $K\!=\!5$ (13\% and 6\% of the steps, respectively).

\begin{figure}[!h]
  \centering
  \input{figures/k_mcl_stats}
  \caption{\textbf{Validation statistics of the hypotheses, during offline training.} On the same runs as \autoref{fig:oracle_vs_k}, we report the best-of-$K$ distance  to the expert of the closest hypothesis, for the path $\mathbf{r}$ (a) and the temporal trajectory $\mathbf{s}$ (b),
    against the number of training samples seen. All distances are the
    smooth-$\ell_1$ of the training loss.}
  \label{fig:supp_k_mcl_stats}
\end{figure}
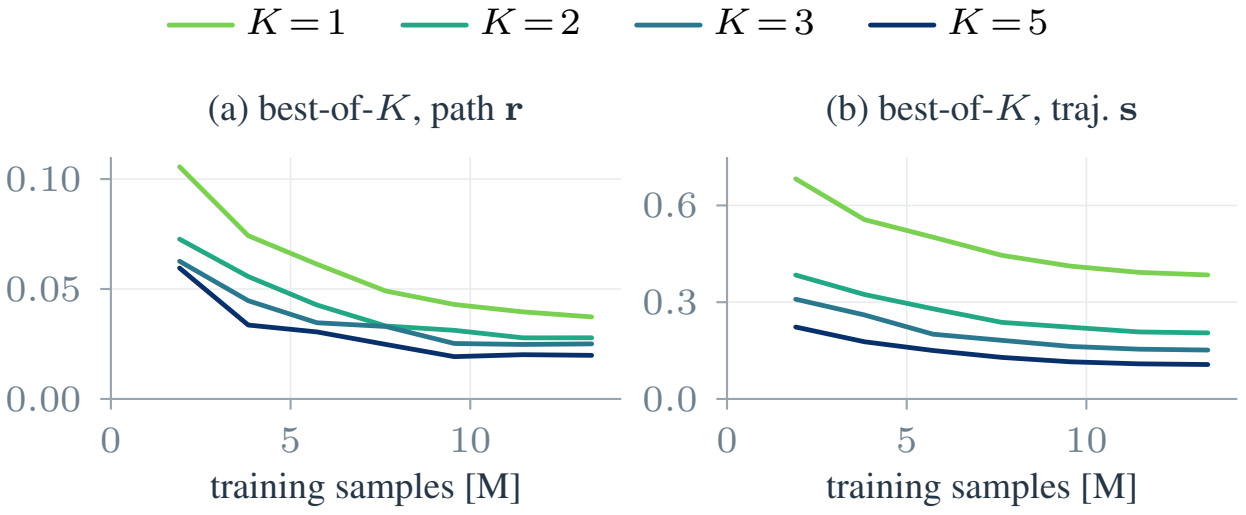

\autoref{fig:supp_k_mcl_stats} shows a similar phenomenon during training: from $K\!=\!1$ to $K\!=\!5$, the best-of-$K$ distance to
the expert drops by 72\% on the temporal trajectory $\mathbf{s}$ (0.38 to 0.11), while it only decreases by 47\% on the
path $\mathbf{r}$ (0.037 to 0.020).

\label{sec:supp_k_stats}

\pagebreak
\subsection{Training data mix analysis}
\label{sec:supp_data}
\label{sec:supp_mix}

\autoref{tab:supp_mix} details the two driving datasets and what one epoch draws
from their mix.
A recording is kept when the expert completes more than 94\% of its route with no infraction other than minimum
speed or leaving the route lanes. Each epoch draws \num{955584} samples, 34.6\% of them from LEAD.

\input{tables/supp_mix}

\label{sec:supp_data_style}

We further analyze the two experts on overlapping routes. We consider a route the same when their first frames have the same ego position, heading, target point and
first ten points of the navigation route. \num{2765} routes are recorded in both datasets. For each route, we take the stretch of road both experts cover, i.e., up to the length of the shorter of the two datasets' longest recordings, and compute the ego speed from the
positions recorded every \SI{0.25}{\second}.
On the \num{2722} routes where this stretch reaches \SI{50}{\metre}, we observe that the LEAD expert is slower than SimLingo's PDM-Lite expert: its average
speed is 15\% lower on the median route.
Route by route, both experts stop for similar shares of the time, so the difference lies in their pace: while moving,
LEAD drives 16\% slower on the median route, is more than 10\% slower on 67\% of the routes, and more than 10\% faster
on only 3\%.

\raggedbottom
\subsection{Sharing the path \texorpdfstring{\vs}{vs.} trajectory modules}
\label{sec:supp_dup_output}
\makeatletter\setlength{\@fptop}{0pt}\setlength{\@fpsep}{\floatsep}\setlength{\@fpbot}{0pt plus 1fil}\makeatother
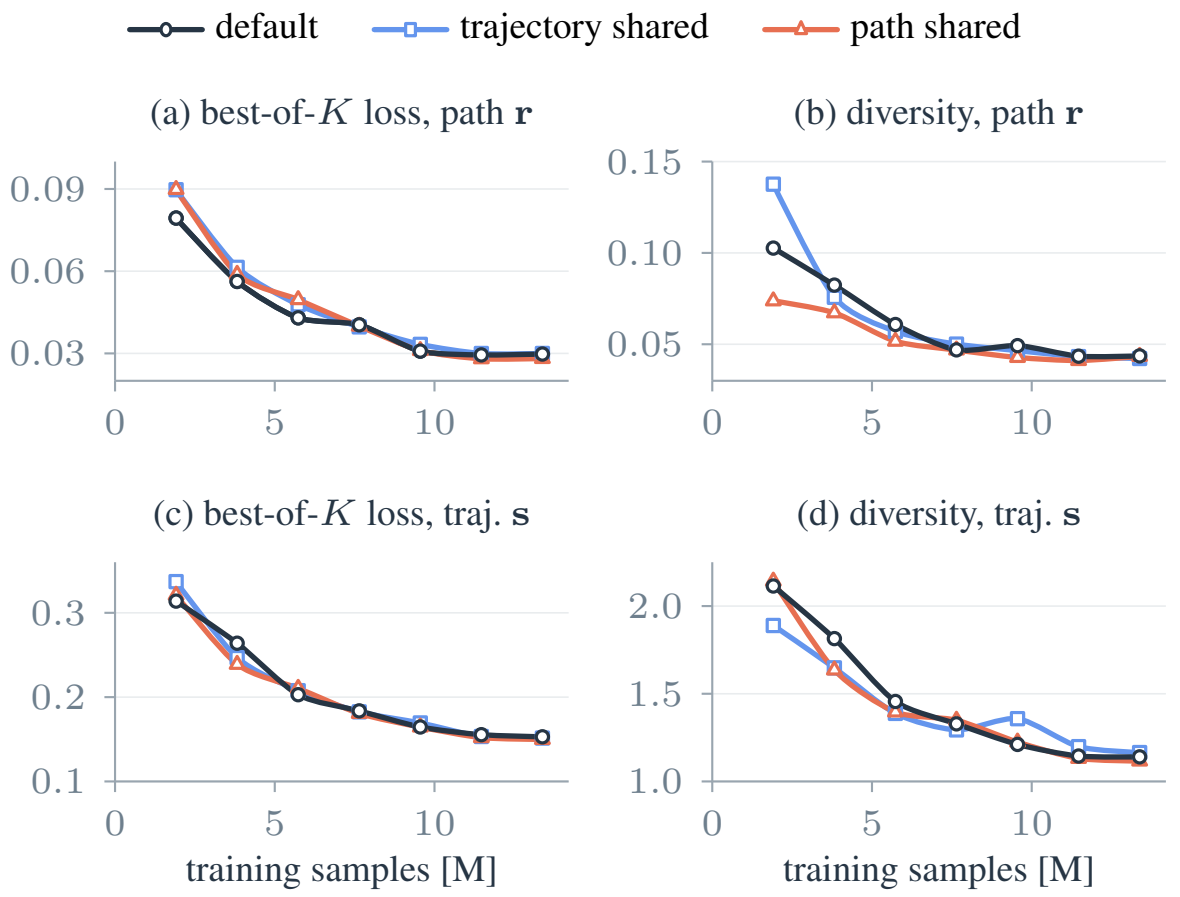
\begin{figure}[t]
  \centering
  \input{figures/dup_ablation}
  \caption{\textbf{Validation statistics for the default \ours{} \vs variants with shared path or trajectory modules.} Statistics against the number of training
    samples seen. (a,\,c)~Best-of-$K$ loss (smooth-$\ell_1$ of the WTA
    winner). (b,\,d)~Diversity: mean pairwise smooth-$\ell_1$ distance between the $K\!=\!3$ hypotheses.}
  \label{fig:supp_dup_output}
\end{figure}

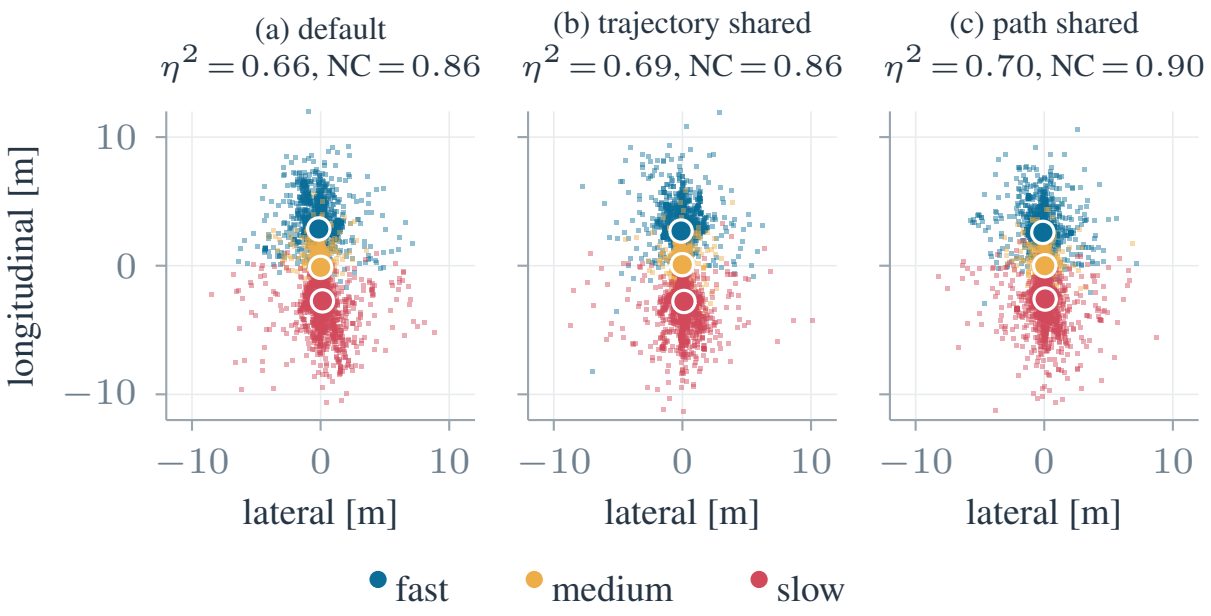
\begin{figure}[t]
  \centering
  \input{figures/dup_offsets}
  \caption{\textbf{Driving specialization for the default \ours{} \vs variants with shared path or trajectory modules.} Frame-centered \SI{2.5}{\second} endpoints
    of the temporal trajectory $\hat{\mathbf{s}}_k$, as in \autoref{fig:specialisation}b, for the three variants,
    over one closed-loop evaluation each (\num{20000} steps sampled, \num{2500} drawn).
    Large markers: per-hypothesis mean. $\eta^2$, NC: as in \autoref{fig:specialisation} and \autoref{fig:supp_specialisation_K5}.}
  \label{fig:supp_dup_offsets}
\end{figure}

By default, each hypothesis of \ours{} has its own set of driving queries and decoders to generate both outputs: a path $\hat{\mathbf{r}}_k$ and a
temporal trajectory $\hat{\mathbf{s}}_k$ (\autoref{sec:mcl}).
We analyze the impact on hypothesis diversity, specialization and closed-loop performance of two variants: the first shares the path queries and decoders across the $K$ hypotheses (``path shared''), the other those of the temporal trajectory
(``trajectory shared'').
As only the parameters are shared, the suffix keeps
$K$ blocks of 30 queries (20 for the path, 10 for the temporal trajectory), and the winner is still chosen on the loss of both outputs (\autoref{eq:wta}).
In all other respects, the three variants use the recipe of \ours{}, without post-training.

\paragraph{Impact on diversity and specialization.}
We report in \autoref{fig:supp_dup_output} the validation loss of the WTA winner (best-of-$K$ loss) and the mean pairwise
hypothesis diversity during training.
First, we note that sharing either set of driving modules does not decrease the final offline diversity metric between hypotheses.
Early in training, sharing reduces diversity on the shared output (at the first validation, ``path shared'' reaches a path diversity of 0.074 vs.\ 0.103 for the default variant, and ``trajectory shared'' a trajectory diversity of 1.89 vs.\ 2.11), but this gap closes during training: by the end, all three variants converge to roughly the same diversity and best-of-$K$ loss on both outputs (within 5\% and 7\% of each other, respectively).
Secondly, the closed-loop driving specialization survives as well. \autoref{fig:supp_dup_offsets} extends the frame-centered panel of
\autoref{fig:specialisation}b for the three variants, on their closed-loop evaluations on Bench2Drive. In all three, the hypotheses
split along the longitudinal axis and hypothesis identity explains from 0.66 to 0.70 of the variance ($\eta^2$) of the
frame-centered \SI{2.5}{\second} endpoints of the temporal trajectories $\hat{\mathbf{s}}_k$.
The fast and slow means sit \SI{2.6}{\metre} to \SI{2.9}{\metre} ahead of and behind the per-step mean, the medium one
within \SI{0.13}{\metre} of it, and their lateral offsets stay within \SI{0.14}{\metre}.
As a result, even with shared temporal trajectory modules (``trajectory shared''), the three hypotheses can be categorized as a fast, a medium and a slow one.
The speed specialization of the hypotheses of \ours{} is therefore not due to the duplication of its temporal
trajectory modules,
since it survives when they are shared: it likely comes from the distribution of the planning data.

\paragraph{Impact on closed-loop driving performance.}
We report in \autoref{tab:supp_dup_output} the closed-loop results on Bench2Drive for each variant: sharing the trajectory or
the path modules lowers DS by 2.2 and 4.0 points and SR by 5.5 and 7.3 points respectively.
Thus, although sharing modules has no visible impact on the offline losses and diversity, nor on the specialization of the closed-loop endpoints,
giving the model hypothesis-specific queries and decoders, for both the path and the trajectory, remains pivotal for driving performance.

\input{tables/supp_dup_output}

\section{Qualitative results}
\label{sec:supp_qualitative}

\begin{figure*}[t]
  \def\tlDir{figures/timelines/lead_brake}
  \def\tlFrames{1/0.5/following, 2/1.5/lead car brakes, 3/7/stopped behind, 4/11.5/lead car leaves, 5/14/road clear}
  \input{figures/timeline}
  \caption{\textbf{Hypotheses along a closed-loop drive: the lead vehicle brakes hard.} Layout of
    \autoref{fig:teaser}, for \ours{}. The scorer executes the fast
    hypothesis while following, the slow one when the lead vehicle brakes and while it stands still, the medium one
    when it leaves, and the fast one again on the clear road.}
  \label{fig:supp_timeline_brake}
\end{figure*}
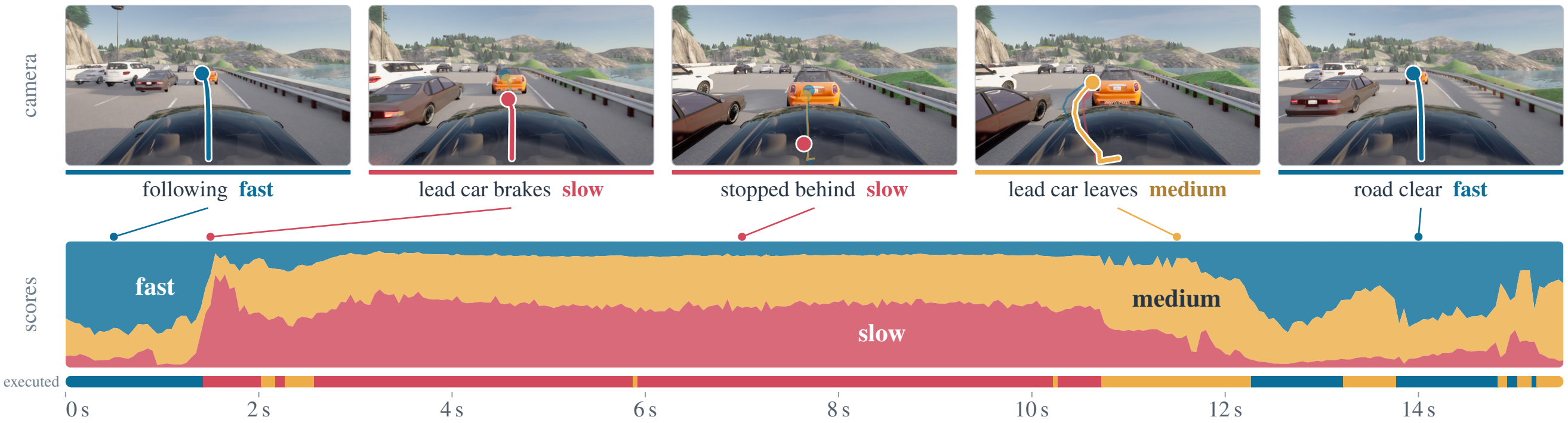

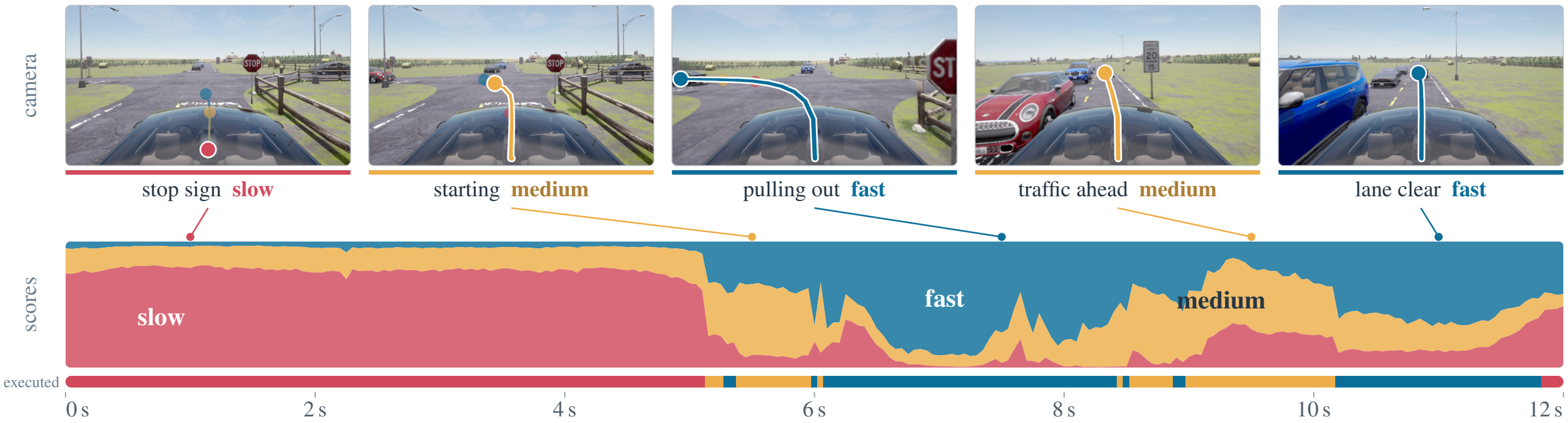
\begin{figure*}[t]
  \def\tlDir{figures/timelines/stop_sign}
  \def\tlFrames{1/1/stop sign, 2/5.5/starting, 3/7.5/pulling out, 4/9.5/traffic ahead, 5/11/lane clear}
  \input{figures/timeline}
  \caption{\textbf{Hypotheses along a closed-loop drive: stop sign.} Layout of \autoref{fig:teaser}, for \ours{}. The scorer executes the slow hypothesis at the stop sign, the medium one
    to start, the fast one to pull out, the medium one behind slower traffic, and the fast one again once the lane
    is clear.}
  \label{fig:supp_timeline_stop}
\end{figure*}

\paragraph{Qualitative images.}
\label{sec:supp_timelines}
\autoref{fig:supp_timeline_cyclists}, \autoref{fig:supp_timeline_brake} and \autoref{fig:supp_timeline_stop}
show three more driving examples from a Bench2Drive evaluation of \ours{}.
In each drive, the executed hypothesis follows the scene: the slow one while
the ego waits (behind the cyclists, behind the stopped vehicle, at the stop sign), the medium one when it starts or
overtakes, and the fast one on a clear road. The scores are less peaked than in \autoref{fig:teaser}. Behind the
stopped vehicle (\autoref{fig:supp_timeline_brake}), the slow hypothesis keeps on average half of the score mass
and the medium one 38\%, but the scorer executes the slow one at 94\% of these steps. At the stop sign
(\autoref{fig:supp_timeline_stop}), it executes the slow one at every step.

\begin{figure*}[t]
  \def\tlDir{figures/timelines/cyclists}
  \def\tlFrames{1/1/open road, 2/4.5/cyclists ahead, 3/12.5/left lane busy, 4/16/overtaking, 5/19/lane clear}
  \input{figures/timeline}
  \caption{\textbf{Hypotheses along a closed-loop drive: cyclists in the lane.} Layout of \autoref{fig:teaser}, for
    \ours{}, on a Bench2Drive route with two cyclists in the lane (the drive
    of \autoref{fig:overview}, whose step is the frame at \SI{12.5}{\second}). The scorer executes the fast
    hypothesis on the open road, the slow one behind the cyclists while the left lane is busy, the medium one to
    overtake them, and the fast one again once the lane is clear.}
  \label{fig:supp_timeline_cyclists}
\end{figure*}
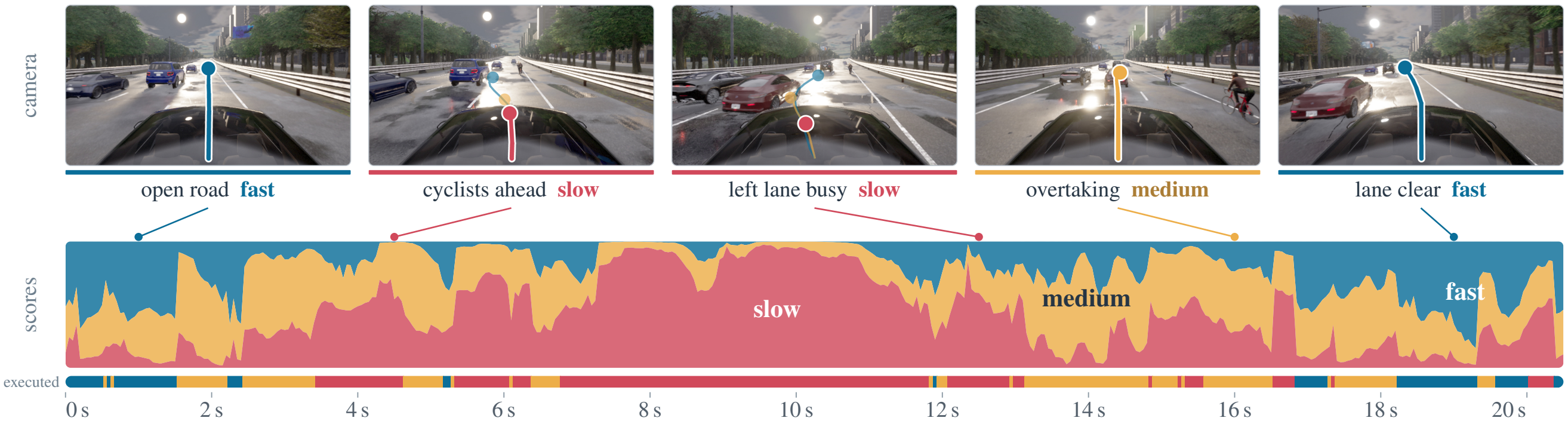

%% file: tables/supp_training_tasks.tex
\begin{table}[t]
\caption{\textbf{Training tasks inherited from SimLingo}~\citep{renz2025simlingo}.
``Plan'' specifies the type of driving supervision in a given sample.}
\label{tab:supp_training_tasks}
\centering\footnotesize
\let\ttorig\texttt\renewcommand{\texttt}[1]{{\scriptsize\ttorig{#1}}}
\setlength{\tabcolsep}{2.5pt}
\begin{tabularx}{\columnwidth}{@{}l>{\raggedright\arraybackslash}X>{\raggedright\arraybackslash}X>{\raggedright\arraybackslash}p{1.75cm}@{}}
\toprule
Task & Prompt (after speed and command) &
Teacher-forced answer
& Plan \\
\midrule
Driving & \texttt{Predict the waypoints.} & \texttt{Waypoints:} & Expert \\
\addlinespace
\begin{tabular}[t]{@{}l@{}}Commentary\\(CoT)\end{tabular} & \texttt{What should the ego do next?} & Intended action (e.g., \texttt{Slowing down for a pedestrian. Waypoints:}) & Expert \\
\addlinespace
VQA & \texttt{Q:} and a question about the scene & \texttt{A:} and the answer & Expert \\
\addlinespace
Dreamer & Driving instruction, e.g., \texttt{Continue driving on your current lane.}; optional \texttt{<SAFETY>} flag & \texttt{Following the given instruction. Waypoints:}; if flagged and unsafe, why it is ignored & Dreamer plan for the instruction; expert if unsafe \\
\bottomrule
\end{tabularx}
\end{table}

%% file: tables/posttrain_data.tex
\begin{table}[t]
  \centering
  \small\setlength{\tabcolsep}{4pt}
  \caption{\textbf{On-policy post-training data.} Collection: 400 training routes $\times$ 5 seeds,
    frames stored at \SI{4}{\hertz}. Draws per epoch: frames drawn from each frame bucket in one post-training
    epoch.}
  \label{tab:posttrain_data}
  \begin{tabular}{lrrr}
    \toprule
    Frames & \begin{tabular}[b]{@{}c@{}}Train\\frames\end{tabular} & \begin{tabular}[b]{@{}c@{}}Draws\\per epoch\end{tabular} & \begin{tabular}[b]{@{}c@{}}Share of\\on-policy draws\end{tabular} \\
    \midrule
    Collision window & \num{3299}   & \num{26392}   & 7.9\% \\
    Stall            & \num{58254}  & \num{58254}   & 17.4\% \\
    Ordinary         & \num{250355} & \num{250355}  & 74.7\% \\
    \midrule
    On-policy total  & \num{311908} & \num{335001}  & \\
    Off-policy (expert) & -- & \num{1005003} & \\
    \bottomrule
  \end{tabular}
\end{table}

%% file: tables/supp_b2d_full.tex
\begin{table}[t]
\caption{\textbf{Full Bench2Drive metrics,} including driving score (DS), success rate \% (SR), efficiency \% (Eff.) and comfortness \% (Comf.).
Baselines are the methods of \autoref{tab:bench2drive} that report these numbers in their paper.
In green rows, \ours{}'s performance is reported before and after post-training (\autoref{sec:posttrain}) as a mean $\pm$ std over 3 evaluations.
In gray, BridgeDrive uses camera and LiDAR input. \textbf{Bold} / \underline{underlined}: best / second best image-only VLA.}
\label{tab:supp_b2d_full}
\centering\footnotesize\setlength{\tabcolsep}{1.8pt}
\begin{tabular}{lcccc}
\toprule
Method & DS $\uparrow$ & SR $\uparrow$ & Eff. $\uparrow$ & Comf. $\uparrow$ \\
\midrule
\rowcolor{gray!10} BridgeDrive \citep{bridgedrive2026} & 96.34{\scriptsize$\pm$0.55} & 89.25{\scriptsize$\pm$0.50} & 202.92{\scriptsize$\pm$3.27} & 23.24{\scriptsize$\pm$1.06} \\
\midrule
ORION \citep{fu2025orion}               & 77.74 & 54.62 & 151.48 & 17.38 \\
AutoVLA \citep{zhou2025autovla}         & 78.84 & 57.73 & 146.93 & \underline{39.33} \\
ORION + GeRo \citep{yasarla2026gero}    & 81.90 & 60.10 & 176.51 & \textbf{40.22} \\
SimLingo \citep{renz2025simlingo}       & 85.07{\scriptsize$\pm$0.95} & 67.27{\scriptsize$\pm$2.11} & \textbf{259.23}{\scriptsize$\pm$5.59} & 33.67{\scriptsize$\pm$5.72} \\
TakeVLA \citep{gao2026takevla}          & 89.72 & 73.73 & 249.01 & 30.27 \\
AnchorVLA \citep{anchorvla2026}         & 89.92 & 77.28 & 251.14 & 28.94 \\
FIVE-VLA \citep{oksuz2026fivevla}       & 90.95 & 77.27 & 255.07 & 28.54 \\
LinkVLA \citep{linkvla2026}             & 91.01 & 74.55 & \underline{255.84} & 34.62 \\
\midrule
\rowcolor{nicegreen!20!white} \ours{} & \underline{91.50}{\scriptsize$\pm$0.36} & \underline{78.64}{\scriptsize$\pm$1.57} & 252.03{\scriptsize$\pm$1.22} & 24.76{\scriptsize$\pm$1.28} \\
\rowcolor{nicegreen!20!white} \quad + post-training & \textbf{92.59}{\scriptsize$\pm$0.49} & \textbf{80.76}{\scriptsize$\pm$2.23} & 252.50{\scriptsize$\pm$2.71} & 23.80{\scriptsize$\pm$0.56} \\
\bottomrule
\end{tabular}
\end{table}

%% file: tables/single_head.tex
\begin{table}[t]
\caption{\textbf{Driving with one hypothesis.} Bench2Drive results of \ours{} ($K\!=\!3$) when driving with the same hypothesis at every step of every route. Driven hypotheses (``Driven hyp.'')
are named by their mean planned speed.
``Veh.'' stands for the number of
vehicle collisions, ``Timeouts'' for the number of route and scenario timeouts. ``Speed'' displays the mean ego speed over the routes (m/s), stops included. One evaluation each.
}%
\label{tab:single_head}
\centering\small\setlength{\tabcolsep}{2.5pt}
\begin{tabular}{lccccc}
\toprule
Driven hyp. & DS $\uparrow$ & SR $\uparrow$ & Veh. $\downarrow$ & Timeouts $\downarrow$ & Speed \\
\midrule
Fast         & 86.68 & 69.55 & 59 & 4  & 3.27 \\
Medium       & 90.58 & 79.55 & 32 & 8  & 2.24 \\
Slow         & 85.24 & 68.18 & 32 & 42 & 1.02 \\
\bottomrule
\end{tabular}
\end{table}

%% file: tables/supp_posttrain_scenarios.tex
\begin{table}[t]
\caption{\textbf{Impact of post-training, per Bench2Drive scenario,} whose mean driving score rises
(improved) or drops (harmed) by at least 4 points with post-training. The other 31 scenarios, changed by less, are not reported.
``DS'' is the mean driving score over the 5 routes of each scenario and ``Success'' the mean number of successful routes out of 5. ``$\Delta$Veh.'' indicates the change in the mean
number of vehicle collisions. We report mean values over 3 evaluations of the initial (Init.) and post-trained (Post) model.}
\label{tab:supp_posttrain_scenarios}
\centering\scriptsize\setlength{\tabcolsep}{3pt}
\begin{tabular}{@{}lccr@{}}
\toprule
 & DS $\uparrow$ & Success $\uparrow$ & \\
Scenario & Init.$\to$Post & Init.$\to$Post & $\Delta$Veh. \\
\midrule
\multicolumn{4}{l}{\textit{Improved}} \\
OppositeVehicleRunningRedLight      &  86.1$\to$100.0 & 4.0$\to$5.0 & $-1.0$ \\
ConstructionObstacle                &  87.9$\to$100.0 & 3.7$\to$5.0 & $-1.3$ \\
SignalizedJunctionLeftTurnEnterFlow &  81.1$\to$92.0 & 2.7$\to$4.0 & $-1.0$ \\
StaticCutIn                         &  90.5$\to$100.0 & 4.0$\to$5.0 & $-0.7$ \\
HighwayExit                         &  61.4$\to$68.3 & 0.7$\to$0.7 & $-0.3$ \\
ParkingExit                         &  93.8$\to$100.0 & 4.7$\to$5.0 & $-0.3$ \\
NonSignalizedJunctionLeftTurn       &  88.0$\to$94.0 & 3.3$\to$4.0 & $-1.0$ \\
SequentialLaneChange                &  85.1$\to$89.3 & 3.3$\to$3.7 & $-0.7$ \\
NonSignalizedJunctionLeftTurnEnterFlow &  87.2$\to$91.2 & 3.3$\to$4.0 & $-0.3$ \\
\midrule
\multicolumn{4}{l}{\textit{Harmed}} \\
OppositeVehicleTakingPriority       &  89.3$\to$81.3 & 3.7$\to$2.7 & $+1.0$ \\
AccidentTwoWays                     &  90.5$\to$82.6 & 3.7$\to$3.3 & $+1.3$ \\
VehicleOpensDoorTwoWays             &  85.0$\to$79.2 & 2.3$\to$2.3 & $+1.0$ \\
VehicleTurningRoutePedestrian       & 100.0$\to$95.6 & 5.0$\to$4.7 & $+0.7$ \\
\bottomrule
\end{tabular}
\end{table}

%% file: tables/supp_posttrain_infractions.tex
\begin{table}[t]
\caption{\textbf{Infractions before and after post-training.} Number of infractions of each type over the 220
Bench2Drive routes, for \ours{} before (``Learned scorer'') and after the on-policy
post-training (``+ post-training'') of \autoref{sec:posttrain}. Mean $\pm$ std over 3 evaluations.
}
\label{tab:supp_posttrain_infractions}
\centering\small\setlength{\tabcolsep}{4pt}
\begin{tabular}{lr@{\,$\pm$\,}lr@{\,$\pm$\,}l}
\toprule
Infraction $\downarrow$ & \multicolumn{2}{c}{Learned scorer} & \multicolumn{2}{c}{+ post-training} \\
\midrule
Collisions with vehicles    & 34.0 & 2.6 & \textbf{30.3} & 2.5 \\
Collisions with pedestrians & \textbf{1.7}  & 0.6 & 2.0  & 0.0 \\
Collisions with layout      & 1.7  & 0.6 & \textbf{0.7}  & 1.2 \\
Red lights run              & \textbf{0.0}  & 0.0 & 0.7  & 1.2 \\
Stop signs run              & 0.7  & 0.6 & \textbf{0.3}  & 0.6 \\
Route deviations            & 7.7  & 2.1 & \textbf{6.0}  & 2.0 \\
Outside route lanes         & 5.0  & 1.0 & \textbf{4.3}  & 1.2 \\
Agent blocked               & 0.7  & 1.2 & \textbf{0.0}  & 0.0 \\
Route timeouts              & \textbf{0.3}  & 0.6 & 0.7  & 0.6 \\
Scenario timeouts           & 4.0  & 1.0 & \textbf{3.7}  & 0.6 \\
Yield to emergency vehicle  & \textbf{4.3}  & 0.6 & 4.7  & 0.6 \\
\midrule
All collisions              & 37.3 & 2.3 & \textbf{33.0} & 3.6 \\
\bottomrule
\end{tabular}
\end{table}

%% file: tables/supp_f2d_categories.tex
\begin{table}[t]
\caption{\textbf{Fail2Drive results per scenario category.} Harmonic mean (HM) of the driving score and success rate on the generalization
routes of each scenario category of Fail2Drive~\citep{fail2drive}; $\Delta$: relative change (\%) from the
in-distribution routes of the same category. Baselines are numbers published by \citet{fail2drive} (mean of 3
evaluations). For \ours{}, we report one evaluation each. $^\dagger$ indicates the use of six cameras, and gray rows the use of privileged or LiDAR input. \textbf{Bold} / \underline{underlined}: best
/ second best image-only method.}
\label{tab:supp_f2d_categories}
\centering\footnotesize\setlength{\tabcolsep}{2pt}
\newcommand{\fdrop}[1]{{\scriptsize\color{black!55}#1}}
\begin{tabular}{@{}lc@{\,}rc@{\,}rc@{\,}rc@{\,}r@{}}
\toprule
Method & \multicolumn{2}{c}{Visual-lon} & \multicolumn{2}{c}{Visual-lat} & \multicolumn{2}{c}{Behavior}
& \multicolumn{2}{c}{Robustness} \\
& HM $\uparrow$ & \fdrop{$\Delta$} & HM $\uparrow$ & \fdrop{$\Delta$} & HM $\uparrow$ & \fdrop{$\Delta$} & HM $\uparrow$ & \fdrop{$\Delta$} \\
\midrule
\rowcolor{gray!10} PlanT~2.0~\citep{gerstenecker2025plant2} & 86.6 & \fdrop{$-$6.2} & 36.2 & \fdrop{$-$44.4} & 36.7 & \fdrop{$-$59.7} & 82.9 & \fdrop{$-$13.7} \\
\rowcolor{gray!10} TF++~\citep{jaeger2023hidden}             & 77.0 & \fdrop{$-$7.8} & 40.4 & \fdrop{$-$30.6} & 47.2 & \fdrop{$-$43.9} & 93.7 & \fdrop{$-$2.2} \\
\midrule
TCP~\citep{wu2022tcp}                        & 31.4 & \fdrop{$-$10.3} & 6.2  & \fdrop{$-$1.4}  & 22.1 & \fdrop{$-$30.6} & 42.8 & \fdrop{$+$3.6} \\
UniAD$^\dagger$~\citep{hu2023uniad}          & 26.3 & \fdrop{$+$4.6}  & 13.0 & \fdrop{$+$84.2} & 17.9 & \fdrop{$-$67.9} & 66.3 & \fdrop{$-$4.7} \\
Orion$^\dagger$~\citep{fu2025orion}          & 53.0 & \fdrop{$-$9.6}  & 34.0 & \fdrop{$+$47.9} & 35.4 & \fdrop{$-$34.0} & 66.0 & \fdrop{$-$8.4} \\
HiP-AD$^\dagger$~\citep{tang2025hipad}       & 70.9 & \fdrop{$-$5.6}  & 40.8 & \fdrop{$-$27.1} & 42.6 & \fdrop{$-$46.6} & 82.3 & \fdrop{$+$4.1} \\
SimLingo~\citep{renz2025simlingo}            & 71.1 & \fdrop{$-$9.0}  & 45.9 & \fdrop{$-$32.2} & 31.2 & \fdrop{$-$64.2} & 86.8 & \fdrop{$-$5.9} \\
\midrule
\rowcolor{nicegreen!20!white} \ours{}                  & \underline{74.3} & \fdrop{$-$7.7} & \textbf{67.3} & \fdrop{$-$9.9}  & \underline{49.6} & \fdrop{$-$45.4} & \underline{87.2} & \fdrop{$-$3.7} \\
\rowcolor{nicegreen!20!white} \quad + post-training    & \textbf{79.0}    & \fdrop{$-$5.2} & \underline{61.3} & \fdrop{$-$20.8} & \textbf{53.5} & \fdrop{$-$41.2} & \textbf{88.3} & \fdrop{$-$0.1} \\
\bottomrule
\end{tabular}
\end{table}

%% file: tables/oracle.tex
\begin{table}[t]
\caption{\textbf{Scoring policy ablation} on Bench2Drive, comparing our learned scorer with
  privileged scorers, derived from experts introduced in \autoref{sec:supp_priv_experts} (gray rows).
  Switch: share of agent steps at which the selected hypothesis changes.
 Scores are averaged over 3 evaluations for \ours{}, over 2 for the privileged scorers.}
\label{tab:oracle}
\centering\small\setlength{\tabcolsep}{3pt}
\begin{tabular}{lrrr}
\toprule
Selection & DS $\uparrow$ & SR $\uparrow$ & Switch (\%) \\
\midrule

\rowcolor{nicegreen!20!white} Learned scorer     & 91.50 & 78.64 & 9.1 \\
\rowcolor{nicegreen!20!white} \quad + post-training   & 92.59 & 80.76 & 9.6 \\
\midrule
\rowcolor{gray!10} PDM score expert filter & 92.56 & 81.36 & 17.0 \\
\rowcolor{gray!10} LEAD expert scorer     & 93.23 & 81.82 & 12.9 \\
\bottomrule
\end{tabular}
\end{table}

%% file: tables/supp_backbone_internvl.tex
\begin{table}[t]
\caption{\textbf{\ours{} with another backbone.} Bench2Drive results of \ours{} with the FastVLM backbone (the model of \autoref{tab:bench2drive}) and the
InternVL2-1B backbone of SimLingo~\cite{renz2025simlingo}, trained and post-trained in the same way.
$\pm$: std over 3 evaluations.}
\label{tab:supp_backbone_internvl}
\centering\small
\begin{tabular}{lll}
\toprule
Backbone & DS $\uparrow$ & SR $\uparrow$ \\
\midrule
InternVL2-1B & 89.20\,{\scriptsize$\pm$0.06} & 74.55\,{\scriptsize$\pm$0.00} \\
\rowcolor{nicegreen!20!white} FastVLM-0.5B & 92.59\,{\scriptsize$\pm$0.49} & 80.76\,{\scriptsize$\pm$2.23} \\
\bottomrule
\end{tabular}
\end{table}

%% file: tables/supp_masking.tex
\begin{table}[t]
\caption{\textbf{Masking between hypothesis blocks.} Closed-loop Bench2Drive results of \ours{},
before post-training for both rows, with masked, independent hypothesis blocks and with the default causal attention
between the $K$ blocks. Coll.: total number of collisions, with the layout, pedestrians and vehicles. Masked: one evaluation; causal: the model of
\autoref{tab:bench2drive} before post-training, mean and standard deviation over 3 evaluations.}
\label{tab:supp_masking}
\centering\small\setlength{\tabcolsep}{3pt}
\begin{tabular}{llll}
\toprule
Attention & DS $\uparrow$ & SR $\uparrow$ & Coll. $\downarrow$ \\
\midrule
Masked & 89.76 & 74.09 & 38 \\
\rowcolor{nicegreen!20!white} Causal & \textbf{91.50}\,{\scriptsize$\pm$0.36} & \textbf{78.64}\,{\scriptsize$\pm$1.57} & \textbf{37.3} \\
\bottomrule
\end{tabular}
\end{table}

%% file: tables/supp_scorer_queries.tex
\begin{table}[!h]
\caption{\textbf{Number of scoring queries.} Closed-loop Bench2Drive results of \ours{}, before post-training for several
numbers $n$ of scoring queries. $\pm$: standard
deviation over 3 evaluations.
}
\label{tab:supp_scorer_queries}
\centering\small
\begin{tabular}{cll}
\toprule
\# scoring queries ($n$) & DS $\uparrow$ & SR $\uparrow$ \\
\midrule
3  & 88.36\,{\scriptsize$\pm$0.43} & 72.73\,{\scriptsize$\pm$1.21} \\
9  & 90.18\,{\scriptsize$\pm$0.50} & 76.06\,{\scriptsize$\pm$1.39} \\
\rowcolor{nicegreen!20!white} 15 & \textbf{91.50}\,{\scriptsize$\pm$0.36} & \textbf{78.64}\,{\scriptsize$\pm$1.57} \\
\bottomrule
\end{tabular}
\end{table}

%% file: tables/supp_scorer_per_block.tex
\begin{table}[t]
\caption{\textbf{Per-block scoring queries.} Bench2Drive results of \ours{} ($K\!=\!3$) with 18 scoring queries,
either appended after the last hypothesis block (trailing) or split
into one group of 6 per hypothesis block (per block).
Coll.: collisions (layout\,/\,pedestrian\,/\,vehicle). One evaluation each.}
\label{tab:supp_scorer_per_block}
\centering\small
\begin{tabular}{lcccc}
\toprule
Scoring queries & Count & DS $\uparrow$ & SR $\uparrow$ & Coll. $\downarrow$ \\
\midrule
Trailing  & 18           & \textbf{90.27} & \textbf{76.36} & 41 (1/2/38) \\
Per block & $3\times6$   & 89.10          & 72.73          & 41 (1/1/39) \\
\bottomrule
\end{tabular}
\end{table}

%% file: tables/supp_posttrain_modules.tex
\begin{table}[!h]
\vspace*{6pt}
\caption{\textbf{Which modules to post-train.} Bench2Drive results of \ours{} after the on-policy
post-training of \autoref{sec:posttrain}, with the same data, losses and schedule, when different modules are trained
(the rest is frozen). Trained: number
of trained parameters.
We report one evaluation each, except the row marked $^\dagger$ that gives the mean of 3 evaluations.}
\label{tab:supp_posttrain_modules}
\centering\small\setlength{\tabcolsep}{4pt}
\begin{tabular}{lrrr}
\toprule
Post-trained modules & Trained & DS $\uparrow$ & SR $\uparrow$ \\
\midrule
None (initial model)$^\dagger$         & --              & 91.50 & 78.64 \\
Full model                             & 150\,M          & 91.63 & 78.60 \\
Scorer heads                           & 0.69\,M         & 90.48 & 77.70 \\
\rowcolor{nicegreen!20!white} Scorer heads + scoring queries$^\dagger$ & 0.70\,M        & \textbf{92.59} & \textbf{80.76} \\
\bottomrule
\end{tabular}
\end{table}

%% file: figures/specialisation_k2_k5.tex
\begin{tikzpicture}
  \colorlet{rankA}{hypSlow}\colorlet{rankB}{hypSlow!50!hypMed}\colorlet{rankC}{hypMed}
  \colorlet{rankD}{hypMed!50!hypFast}\colorlet{rankE}{hypFast}
  \pgfplotsset{
    spec axis/.style={paper axis, width=0.265\linewidth, height=0.265\linewidth, xmin=-12, xmax=12, ymin=-12, ymax=12,
      xtick={-10,0,10}, ytick={-10,0,10}, xlabel={lateral [m]}},
    spec dots/.style={only marks, mark=square*, mark size=0.4pt, fill opacity=0.45, draw opacity=0},
    spec mean/.style={only marks, mark=*, mark size=2.1pt, mark options={draw=white, line width=0.6pt}},
  }
  \begin{axis}[spec axis, name=k2, ylabel={longitudinal [m]}, title={(a) $K\!=\!2$\\$\eta^2\!=\!0.58$\\NC\,$=\!0.99$}]
    \addplot[spec dots, rankA] table[x=lat_1, y=lon_1] {figures/specialisation_k2_k5/K2.dat};
    \addplot[spec dots, rankE] table[x=lat_2, y=lon_2] {figures/specialisation_k2_k5/K2.dat};
    \addplot[spec mean, rankA] table[x=lat, y=lon, restrict expr to domain={\coordindex}{0:0}] {figures/specialisation_k2_k5/K2_means.dat};
    \addplot[spec mean, rankE] table[x=lat, y=lon, restrict expr to domain={\coordindex}{1:1}] {figures/specialisation_k2_k5/K2_means.dat};
  \end{axis}
  \begin{axis}[spec axis, name=k3, at={(k2.south east)}, anchor=south west, xshift=0.15cm, yticklabels={},
      title={(b) $K\!=\!3$\\$\eta^2\!=\!0.66$\\NC\,$=\!0.86$}]
    \addplot[spec dots, rankA] table[x=lat_1, y=lon_1] {figures/specialisation_k2_k5/K3.dat};
    \addplot[spec dots, rankC] table[x=lat_2, y=lon_2] {figures/specialisation_k2_k5/K3.dat};
    \addplot[spec dots, rankE] table[x=lat_3, y=lon_3] {figures/specialisation_k2_k5/K3.dat};
    \addplot[spec mean, rankA] table[x=lat, y=lon, restrict expr to domain={\coordindex}{0:0}] {figures/specialisation_k2_k5/K3_means.dat};
    \addplot[spec mean, rankC] table[x=lat, y=lon, restrict expr to domain={\coordindex}{1:1}] {figures/specialisation_k2_k5/K3_means.dat};
    \addplot[spec mean, rankE] table[x=lat, y=lon, restrict expr to domain={\coordindex}{2:2}] {figures/specialisation_k2_k5/K3_means.dat};
  \end{axis}
  \begin{axis}[spec axis, name=k5, at={(k3.south east)}, anchor=south west, xshift=0.15cm, yticklabels={},
      title={(c) $K\!=\!5$\\$\eta^2\!=\!0.73$\\NC\,$=\!0.70$}]
    \addplot[spec dots, rankA] table[x=lat_1, y=lon_1] {figures/specialisation_k2_k5/K5.dat};
    \addplot[spec dots, rankB] table[x=lat_2, y=lon_2] {figures/specialisation_k2_k5/K5.dat};
    \addplot[spec dots, rankC] table[x=lat_3, y=lon_3] {figures/specialisation_k2_k5/K5.dat};
    \addplot[spec dots, rankD] table[x=lat_4, y=lon_4] {figures/specialisation_k2_k5/K5.dat};
    \addplot[spec dots, rankE] table[x=lat_5, y=lon_5] {figures/specialisation_k2_k5/K5.dat};
    \addplot[spec mean, rankA] table[x=lat, y=lon, restrict expr to domain={\coordindex}{0:0}] {figures/specialisation_k2_k5/K5_means.dat};
    \addplot[spec mean, rankB] table[x=lat, y=lon, restrict expr to domain={\coordindex}{1:1}] {figures/specialisation_k2_k5/K5_means.dat};
    \addplot[spec mean, rankC] table[x=lat, y=lon, restrict expr to domain={\coordindex}{2:2}] {figures/specialisation_k2_k5/K5_means.dat};
    \addplot[spec mean, rankD] table[x=lat, y=lon, restrict expr to domain={\coordindex}{3:3}] {figures/specialisation_k2_k5/K5_means.dat};
    \addplot[spec mean, rankE] table[x=lat, y=lon, restrict expr to domain={\coordindex}{4:4}] {figures/specialisation_k2_k5/K5_means.dat};
  \end{axis}
  \node[anchor=north, font=\scriptsize, text=palInk, yshift=-1pt] at (current bounding box.south)
    {hypotheses from slowest\enspace
     \textcolor{rankA}{\large\textbullet}\textcolor{rankB}{\large\textbullet}\textcolor{rankC}{\large\textbullet}%
     \textcolor{rankD}{\large\textbullet}\textcolor{rankE}{\large\textbullet}\enspace to fastest};
\end{tikzpicture}

%% file: figures/k_mcl_stats.tex
\begin{tikzpicture}
  \definecolor{kOne}{HTML}{7AD151}\definecolor{kTwo}{HTML}{22A884}\definecolor{kThree}{HTML}{2A788E}\definecolor{kFive}{HTML}{08306B}
  \pgfplotsset{
    stat axis/.style={paper axis, width=0.405\linewidth, height=1.6cm, xmin=0, xmax=14.2, ymin=0, xtick={0,5,10}},
    two dec/.style={yticklabel style={/pgf/number format/fixed, /pgf/number format/fixed zerofill, /pgf/number format/precision=2}},
    stat curve/.style={line width=0.9pt},
    K1/.style={kOne}, K2/.style={kTwo}, K3/.style={kThree}, K5/.style={kFive},
  }
  \begin{axis}[stat axis, name=a, ymax=0.11, ytick={0,0.05,0.1}, two dec, title={(a) best-of-$K$, path $\mathbf{r}$}, xlabel={training samples [M]},
      legend to name=kStatsLegend, legend columns=4, legend style={draw=none, font=\scriptsize,
        /tikz/every even column/.append style={column sep=8pt}}, legend image post style={xscale=0.7}]
    \pgfplotsinvokeforeach{1,2,3,5}{
      \addplot[stat curve, K#1] table[x=samples_M, y=best_r] {figures/k_mcl_stats/K#1.dat};
      \addlegendentry{$K\!=\!#1$}
    }
  \end{axis}
  \begin{axis}[stat axis, name=c, at={(a.north east)}, anchor=north west, xshift=0.7cm,
      ymax=0.75, ytick={0,0.3,0.6}, yticklabel style={/pgf/number format/fixed, /pgf/number format/fixed zerofill, /pgf/number format/precision=1},
      xlabel={training samples [M]}, title={(b) best-of-$K$, traj.\ $\mathbf{s}$}]
    \pgfplotsinvokeforeach{1,2,3,5}{
      \addplot[stat curve, K#1] table[x=samples_M, y=best_s] {figures/k_mcl_stats/K#1.dat};
    }
  \end{axis}
  \node[anchor=south, yshift=-1pt] at (current bounding box.north) {\pgfplotslegendfromname{kStatsLegend}};
\end{tikzpicture}

%% file: tables/supp_mix.tex
\begin{table}[h]
\caption{\textbf{Driving data in the mix.}}
\label{tab:supp_mix}
\centering\small\setlength{\tabcolsep}{3pt}
\begin{tabular}{lrrrr}
\toprule
Dataset & Listed & Used & Frames & Per epoch \\
\midrule
SimLingo & \num{16092} & \num{14846} & \num{2040013} & \num{625166} \\
LEAD     & \num{9693}  & \num{8955}  & \num{1037928} & \num{330418} \\
\midrule
Mix      & \num{25785} & \num{23801} & \num{3077941}          & \num{955584} \\
\bottomrule
\end{tabular}
\end{table}

%% file: figures/dup_ablation.tex
\begin{tikzpicture}
  \definecolor{runBoth}{HTML}{263544}\definecolor{runRoute}{HTML}{6495ED}\definecolor{runSpeed}{HTML}{E76F51}
  \pgfplotsset{
    stat axis/.style={paper axis, width=0.36\linewidth, height=1.45cm, xmin=0, xmax=14.2, xtick={0,5,10},
      xmajorgrids=false, ymajorgrids=true, enlarge y limits={abs=0pt}},
    two dec/.style={yticklabel style={/pgf/number format/fixed, /pgf/number format/fixed zerofill, /pgf/number format/precision=2}},
    one dec/.style={yticklabel style={/pgf/number format/fixed, /pgf/number format/fixed zerofill, /pgf/number format/precision=1}},
    stat curve/.style={line width=1.0pt, smooth, tension=0.45, mark size=1.15pt,
      mark options={solid, fill=white, line width=0.6pt}},
    both/.style={runBoth, mark=*},
    route/.style={runRoute, mark=square*},
    speed/.style={runSpeed, mark=triangle*, mark size=1.5pt},
  }
  \begin{axis}[stat axis, name=a, ymin=0.02, ymax=0.10, ytick={0.03,0.06,0.09},
      two dec, title={(a) best-of-$K$ loss, path $\mathbf{r}$},
      legend to name=dupLegend, legend columns=3, legend style={draw=none, font=\scriptsize,
        /tikz/every even column/.append style={column sep=8pt}}, legend image post style={xscale=0.8}]
    \addplot[stat curve, both]  table[x=samples_M, y=loss_r] {figures/dup_ablation/both.dat};  \addlegendentry{default}
    \addplot[stat curve, route] table[x=samples_M, y=loss_r] {figures/dup_ablation/route.dat}; \addlegendentry{trajectory shared}
    \addplot[stat curve, speed] table[x=samples_M, y=loss_r] {figures/dup_ablation/speed.dat}; \addlegendentry{path shared}
    \addplot[stat curve, both, forget plot] table[x=samples_M, y=loss_r] {figures/dup_ablation/both.dat};
  \end{axis}
  \begin{axis}[stat axis, name=b, at={(a.north east)}, anchor=north west, xshift=0.95cm,
      ymin=0.03, ymax=0.15, ytick={0.05,0.1,0.15}, two dec, title={(b) diversity, path $\mathbf{r}$}]
    \pgfplotsinvokeforeach{route,speed,both}{
      \addplot[stat curve, #1] table[x=samples_M, y=div_r] {figures/dup_ablation/#1.dat};
    }
  \end{axis}
  \begin{axis}[stat axis, name=c, at={(a.south west)}, anchor=north west, yshift=-1.2cm,
      ymin=0.1, ymax=0.36, ytick={0.1,0.2,0.3}, one dec,
      xlabel={training samples [M]}, title={(c) best-of-$K$ loss, traj.\ $\mathbf{s}$}]
    \pgfplotsinvokeforeach{route,speed,both}{
      \addplot[stat curve, #1] table[x=samples_M, y=loss_s] {figures/dup_ablation/#1.dat};
    }
  \end{axis}
  \begin{axis}[stat axis, name=d, at={(c.north east)}, anchor=north west, xshift=0.95cm,
      ymin=1.0, ymax=2.25, ytick={1,1.5,2}, one dec, xlabel={training samples [M]}, title={(d) diversity, traj.\ $\mathbf{s}$}]
    \pgfplotsinvokeforeach{route,speed,both}{
      \addplot[stat curve, #1] table[x=samples_M, y=div_s] {figures/dup_ablation/#1.dat};
    }
  \end{axis}
  \node[anchor=south, yshift=-1pt] at (current bounding box.north) {\pgfplotslegendfromname{dupLegend}};
\end{tikzpicture}

%% file: figures/dup_offsets.tex
\begin{tikzpicture}
  \pgfplotsset{
    spec axis/.style={paper axis, width=0.245\linewidth, height=0.245\linewidth, title style={font=\fontsize{6}{7}\selectfont}, xmin=-12, xmax=12, ymin=-12, ymax=12,
      xtick={-10,0,10}, ytick={-10,0,10}, xlabel={lateral [m]}},
    spec dots/.style={only marks, mark=square*, mark size=0.4pt, fill opacity=0.45, draw opacity=0},
    spec mean/.style={only marks, mark=*, mark size=2.1pt, mark options={draw=white, line width=0.6pt}},
  }
  \newcommand{\dupPanel}[4]{%
    \begin{axis}[spec axis, name=#1, title={#2\\#3}, #4]
      \addplot[spec dots, hyp fast] table[x=lat_fast, y=lon_fast] {figures/dup_offsets/#1.dat};
      \addplot[spec dots, hyp med]  table[x=lat_med,  y=lon_med]  {figures/dup_offsets/#1.dat};
      \addplot[spec dots, hyp slow] table[x=lat_slow, y=lon_slow] {figures/dup_offsets/#1.dat};
      \addplot[spec mean, hyp slow] table[x=lat, y=lon, restrict expr to domain={\coordindex}{0:0}] {figures/dup_offsets/#1_means.dat};
      \addplot[spec mean, hyp med]  table[x=lat, y=lon, restrict expr to domain={\coordindex}{1:1}] {figures/dup_offsets/#1_means.dat};
      \addplot[spec mean, hyp fast] table[x=lat, y=lon, restrict expr to domain={\coordindex}{2:2}] {figures/dup_offsets/#1_means.dat};
    \end{axis}}
  \dupPanel{both}{(a) default}{$\eta^2\!=\!0.66$, NC\,$=\!0.86$}{ylabel={longitudinal [m]}}
  \dupPanel{route}{(b) trajectory shared}{$\eta^2\!=\!0.69$, NC\,$=\!0.86$}{at={(both.south east)}, anchor=south west, xshift=10pt, yticklabels={}}
  \dupPanel{speed}{(c) path shared}{$\eta^2\!=\!0.70$, NC\,$=\!0.90$}{at={(route.south east)}, anchor=south west, xshift=10pt, yticklabels={}}
  \node[anchor=north, font=\scriptsize, text=palInk, yshift=-1pt] at (current bounding box.south)
    {\textcolor{hypFast}{\large\textbullet}\,fast\qquad
     \textcolor{hypMed}{\large\textbullet}\,medium\qquad
     \textcolor{hypSlow}{\large\textbullet}\,slow};
\end{tikzpicture}

%% file: tables/supp_dup_output.tex
\begin{table}[t]
\caption{\textbf{Closed-loop driving performance for the default \ours{} \vs variants with shared path or trajectory modules.} Results on Bench2Drive, without post-training.
Default: mean and standard deviation over 3 evaluations; shared variants: one evaluation each.}
\label{tab:supp_dup_output}
\centering\small\setlength{\tabcolsep}{4pt}
\begin{tabular}{lll}
\toprule
Modules & DS $\uparrow$ & SR $\uparrow$ \\
\midrule
Path shared & 87.54 & 71.36 \\
Trajectory shared & 89.33 & 73.18 \\
\rowcolor{nicegreen!20!white} Default & 91.50\,{\scriptsize$\pm$0.36} & 78.64\,{\scriptsize$\pm$1.57} \\
\bottomrule
\end{tabular}
\end{table}